\pdfoutput=1 
\documentclass[letterpaper]{article} 
\usepackage[ccby]{aaai2027}  
\usepackage[hyphens]{url}  
\usepackage{graphicx} 
\usepackage{amsmath}
\usepackage{amsfonts}
\usepackage{natbib}  
\usepackage{caption} 
\usepackage{algorithm}
\usepackage{algorithmic}

\usepackage{newfloat}
\usepackage{listings}
\DeclareCaptionStyle{ruled}{labelfont=normalfont,labelsep=colon,strut=off} 
\floatstyle{ruled}
\newfloat{listing}{tb}{lst}{}
\floatname{listing}{Listing}

\usepackage{booktabs}

\title{From Prediction to Discovery: Learning Climate Teleconnections
with Graph-Guided State Space Models}

\author{
    Kexuan Zhang\textsuperscript{\rm 1},
    Feini Huang\textsuperscript{\rm 2}\corresponding,
    Paolo Frazzetto\textsuperscript{\rm 2},\\
    Gustau Camps-Valls\textsuperscript{\rm 2},
    Yang Tang\textsuperscript{\rm 1}\corresponding,
    Juergen Kurths\textsuperscript{\rm 3}
}

\affiliations{
    \textsuperscript{\rm 1}East China University of Science and Technology, Shanghai, China\\
    \textsuperscript{\rm 2}Image Processing Laboratory, Universitat de Val\`encia, Valencia, Spain\\
    \textsuperscript{\rm 3}Humboldt-Universit\"at zu Berlin, Berlin, Germany
}

\begin{document}

\maketitle

\begin{abstract}
Climate teleconnections play a fundamental role in shaping regional climate variability, yet identifying physically meaningful interactions between geographically distant regions remains a longstanding challenge. Conventional correlation-based approaches often overlook nonlinear and directional climate dependencies, whereas deep learning models provide a powerful alternative for learning complex spatiotemporal interactions from data. We propose ClimFlow, a graph-guided state-space framework that reformulates complementary physical graphs of geographic proximity and atmospheric moisture transport as topology-aware ordering policies for selective state-space models. Building upon a trained forecasting model, we further develop a directional counterfactual intervention framework to quantify directed regional influences and identify model-implied directional teleconnections. Experiments on 46 IPCC AR6 land regions demonstrate that ClimFlow consistently outperforms representative GNN- and Transformer-based forecasting baselines. Beyond forecasting, the proposed model-based counterfactual analysis yields responses consistent with established teleconnection pathways linking the Amazon, Southern Africa, the Middle East, and the South Asia–Tibetan Plateau region, while revealing shared patterns of remote land–atmosphere feedback and potential cascading climate interactions. These findings highlight the potential of ClimFlow as a physically informed hypothesis-generation framework for exploring global climate interactions, bridging predictive modeling and scientific discovery.
\end{abstract}

\begin{links}
\link{Code}{https://github.com/zkkkkkkkkkkx/Implementation-of-ClimFlow-}
\end{links}

\section{Introduction}
Climate teleconnections are long-range linkages that couple climate and land surface variables across geographically distant regions, strongly organizing the dynamics of the Earth system. Through atmospheric wave propagation, oceanic heat transport, and land-atmosphere feedback, these remote interactions govern regional hydroclimate states and climate anomalies \cite{boers2019complex,cardil2023climate}. Consequently, diagnosing and quantifying teleconnections are essential for advancing fundamental understanding of climate dynamics and improving subseasonal-to-seasonal prediction capabilities \cite{liu2023teleconnections}. However, the large distance (typically thousands of kilometers) and the time-lagged nature of teleconnection pathways pose a persistent challenge in their identification and understanding \cite{bridgman2014global}. Existing approaches to climate teleconnection analysis span several methodological paradigms. Correlation analysis and climate networks characterize statistical associations and large-scale climate connectivity \cite{cionni2022seasonal,kawale2013graph,steinhaeuser2012multivariate}, causal discovery methods identify directional and time-lagged dependencies under appropriate assumptions \cite{ebert2012causal,runge2015identifying}, and event-synchronization networks uncover spatial dependencies among extreme climate events \cite{boers2019complex,cai2026global}. Despite these advances, how regional climate perturbations translate into remote responses within learned predictive dynamics remains less explored.

Recent advances in deep learning have achieved remarkable success in weather forecasting by learning complex spatiotemporal representations from large-scale observations \cite{bi2022pangu,pathak2022fourcastnet,doi:10.1126/science.adi2336}. Among various architectures, graph neural networks (GNNs) \cite{scarselli2008graph} are particularly appealing for teleconnection analysis, as they naturally represent the Earth as a graph, where nodes encode geographic locations and edges encode potential interactions \cite{oskarsson2024probabilistic}. This allows the model to learn interdependencies directly from data rather than relying on pre-specified indices. Thus, GNNs could uncover teleconnection pathways that conventional approaches may overlook.

However, message-passing GNNs struggle with long-range dependencies \cite{wu2020comprehensive,alon2021bottleneck}, Graph Transformers pay a quadratic cost for global attention \cite{ma2023graph,bai2025t}, and state-space models (SSMs) \cite{gu2021efficiently,gu2023mamba} are efficient on long sequences but are not designed for graph-structured interactions.

To address these challenges, we propose \textbf{ClimFlow}, a graph-guided state-space framework that reformulates complementary physical graph priors as topology-aware node ordering for selective state-space models. Geographic-proximity and moisture-transport priors thus guide the model without conventional graph propagation. Building on a trained forecasting model, we further develop a directional counterfactual analysis framework to discover directed climate teleconnections, transforming deep climate forecasting from prediction to scientific discovery. Our main contributions are summarized as follows:

\begin{enumerate}

\item
We propose \textbf{ClimFlow}, which reformulates complementary physical graph priors as graph-guided ordering policies for selective state-space models, so that geographic-proximity and moisture-transport priors guide two dedicated branches.

\item
We develop a counterfactual intervention framework that quantifies directed inter-regional influences in trained forecasting models. Beyond conventional explainability, the proposed framework transforms predictive models into a scientific analysis framework for investigating learned climate interactions, with global teleconnection discovery as a representative application.

\item
Extensive experiments demonstrate the effectiveness of ClimFlow on climate forecasting. Moreover, the discovered teleconnections are consistent with the established climate knowledge, while additionally revealing previously unexplored candidate pathways, highlighting the potential of deep learning for scientific discovery.
\end{enumerate}

\section{Related Work}
\subsection{Graph Learning for Climate Modeling}

Deep learning has substantially advanced weather and climate forecasting, with representative models such as Pangu-Weather \cite{bi2022pangu}, FourCastNet \cite{pathak2022fourcastnet}, and GraphCast \cite{lam2023learning} achieving remarkable performance on regular latitude–longitude grids. However, modeling the long-range interactions underlying climate teleconnections remains challenging. Graph neural networks (GNNs) naturally represent dynamical systems on graphs \cite{cappi2026discovering} and nonlocal climate relationships \cite{wu2020comprehensive,gat,romanova2024gnn}, but their reliance on localized message passing makes them prone to over-squashing and information bottlenecks when capturing long-range dependencies \cite{alon2021bottleneck}. Graph Transformers mitigate this limitation through global self-attention \cite{yun2019graph,rampavsek2022recipe}, yet their quadratic computational complexity and relatively weak structural inductive bias hinder scalability to large climate graphs \cite{wu2023sgformer,ma2023graph}. More recently, state-space models such as Mamba \cite{gu2023mamba} have emerged as an efficient alternative for long-range sequence modeling. Although several graph Mamba variants have been proposed \cite{wang2025mamba,patro2024simba}, they are designed for general graph representation learning and do not explicitly incorporate the physical interaction mechanisms underlying climate teleconnections. Consequently, existing methods remain limited in jointly achieving efficient long-range modeling and physically grounded learning of climate interactions \cite{wang2024graph}.

\subsection{Teleconnection Discovery in Climate Modeling}
Teleconnections are long-range interactions that couple geographically distant climate and land surface variables and are fundamental to understanding regional climate variability and extreme events \cite{liu2023teleconnections,hu2025asian}. Early studies employed statistical dependency measures, including Pearson correlation, lagged correlation, and climate networks, to characterize large-scale climate connectivity and identify canonical teleconnection patterns \cite{steinhaeuser2012multivariate,kawale2013graph,martinez2021precipitation,rieger2021lagged}. However, statistical associations alone cannot reliably distinguish direct interactions from common climate drivers. Causal discovery methods, including constraint-based graphical models, Granger causality, and PCMCI, have been developed to identify directional and time-lagged dependencies from climate observations \cite{ebert2012causal,runge2015identifying,runge2019detecting,silva2021detecting}. Nevertheless, their physical interpretation remains sensitive to underlying assumptions and potential confounding factors \cite{chauhan2024global}. Complementary approaches based on event-synchronization networks characterize long-range dependencies among extreme climate events \cite{boers2019complex,cai2026global}, while explainable deep learning provides additional insights into climate relationships learned by predictive models \cite{liu2023explainable}.

\begin{figure*}[t]
\centering
\includegraphics[width=0.7\linewidth]{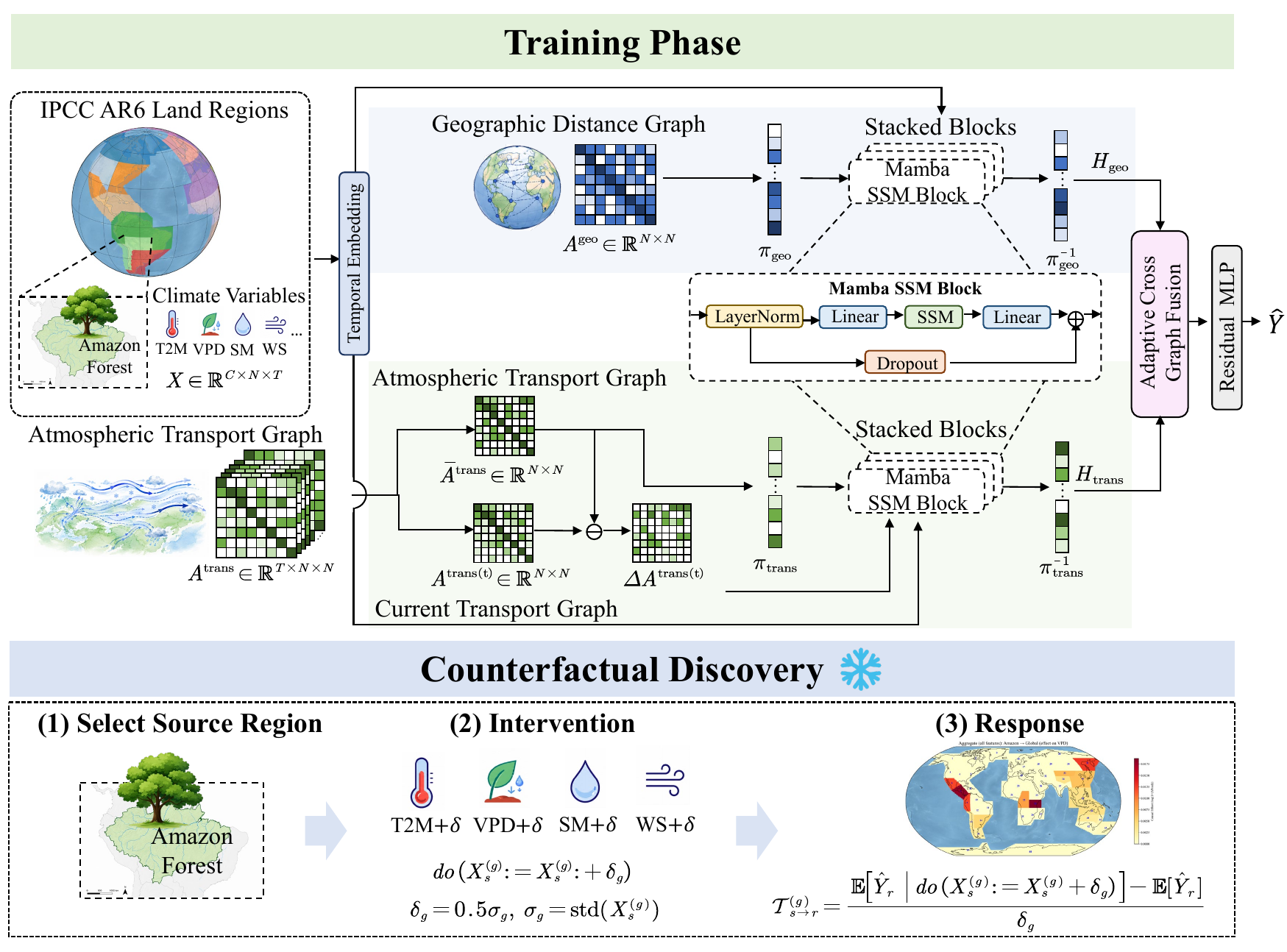}
\caption{Overview of ClimFlow. The architecture integrates two complementary physical graphs, a geographic distance graph and a seasonal atmospheric moisture transport graph. Further directional counterfactual teleconnection discovery is conducted for strength quantifications.}
\label{structure}
\end{figure*}
\section{Method}
\subsection{Problem Formulation}
Climate variables exhibit strong spatial heterogeneity across geographic regions, whereas teleconnections are primarily observed at regional rather than grid-cell scales. We therefore formulate climate forecasting as a graph-based spatio-temporal learning problem over regional climate patches. Let $\mathcal G=(\mathcal V,\mathcal E)$ denote a graph consisting of $N=|\mathcal V|$ nodes, where each node represents a geographical region and edges encode spatial relationships. Each node $i\in\mathcal V$ is associated with a multivariate time series, with $\mathbf{x}_i^{(t)}\in\mathbb R^C$ denoting the observations of $C$ climate variables at time step $t$. Given observations from the previous $T_{\rm in}$ time steps, the objective is to learn a mapping $f_\theta:\mathbb R^{C\times N\times T_{\rm in}}\rightarrow\mathbb R^{D\times N\times T_{\rm out}}$, which predicts $D$ target variables across all $N$ regions for the next $T_{\rm out}$ time steps.

\subsection{Graph-guided Sequentialization}
Figure \ref{structure} gives an overview of ClimFlow. Existing graph-based climate forecasting methods inject spatial inductive biases via graph propagation, in which the graph topology governs feature aggregation. However, selective state-space models propagate information in an ordered sequence rather than through graph neighborhoods, making graph propagation incompatible with Mamba's recurrent state evolution. To bridge this mismatch, we propose a graph-guided sequentialization, which reformulates graph topology as topology-aware ordering policies rather than message-passing operators. We construct two complementary physical graphs, for geographic proximity and for atmospheric moisture transport, whose ordering policies are employed by the dual-path state-space model.
\paragraph{Geographic Distance Graph Construction}
The geographic graph provides a stable structural prior for geographic proximity. We construct a static graph over the 46 Intergovernmental Panel on Climate Change Sixth Assessment Report (IPCC AR6) land regions \cite{ipcc}, where pairwise Haversine distances are converted into edge weights using a Gaussian kernel. Each region is represented by its geographical centroid.
\begin{equation}
A^{\text{geo}}_{ij}=\exp\!\left(-\frac{d_{ij}^2}{2\sigma^2}\right),
\end{equation}
where $d_{ij}$ is the geographical distance between regions $i$ and $j$, and $\sigma$ is the bandwidth parameter of the Gaussian kernel that controls the spatial decay of edge weights. Larger weights are therefore assigned to geographically neighboring regions.
\paragraph{Atmospheric Transport Graph Construction}
Geographical proximity alone cannot capture climate teleconnections, which are primarily mediated by large-scale atmospheric transport. Therefore, we construct a seasonally varying graph from the UTrack moisture-tracking dataset to model long-range teleconnections beyond geographical proximity \cite{tuinenburg2020high}. Let $T_m(s,t)$ denote the fraction of precipitation at location $t$ originating from evaporation at grid cell $s$ in month $m$. The transport contribution from region $i$ to region $j$ is obtained by aggregating grid-level transport fields over each AR6 region,
\begin{equation}
A_{ij}^{\text{trans}(m)}=\frac{\sum_sM_i(s)\,w(s)\,T_m(s,c_j)}{\sum_sM_i(s)\,w(s)},
\end{equation} 
where $M_i(s)$ is the regional mask and $w(s)=\cos(\phi_s)$ is the area weighting factor. Unlike the geographic graph, the transport graph is directional, asymmetric, and seasonally varying, capturing long-range atmospheric transport pathways.

Details of the graph construction are provided in the Appendix.
\subsection{Dual-path State-space Modeling}
We introduce a dual-path framework with two independent selective state-space branches, one geography-guided and one transport-guided.

Given the input $X \in \mathbb{R}^{C \times N \times T_{\text{in}}}$, we first project the temporal observations of each region into a latent representation using a temporal convolution:
\begin{equation}
H=\operatorname{Temporal Embedding}(X)\in \mathbb{R}^{N \times d},
\end{equation}
where $d$ is the hidden dimension. The embedding serves as the shared input for both physical interaction branches.
\paragraph{Geographic Branch}
The geography-guided branch scans regional representations according to a topology-aware node ordering derived from the geographic distance graph. Given the geographic distance graph $A^{\text{geo}}\in\mathbb{R}^{N\times N}$, we derive a deterministic node ordering by ranking nodes according to their weighted degree as
\begin{align}
&\text{deg}^{\text{geo}}(i)=\sum_j A^{\text{geo}}(i,j),\\
&\pi^{\text{geo}}=\operatorname{argsort}(\text{deg}^{\text{geo}},\text{descending}),
\end{align}
where $\pi^{\text{geo}}$ denotes the geographic graph-guided permutation and ${\pi^{\text{geo}}}^{-1}$ restores the original spatial arrangement after spatial scanning. $\operatorname{argsort}(\cdot)$ returns the node permutation that sorts node degrees in descending order. The weighted-degree ordering adopts a hub-first strategy, prioritizing regions with stronger aggregate connectivity in each physical graph. Consequently, highly connected regions contribute to the recurrent states before subsequent regions are processed. Rather than explicitly preserving geographical neighborhoods or tracing individual atmospheric transport pathways, this strategy provides a stable, physically informed ordering policy for selective state-space modeling.
\paragraph{Transport Branch}
Unlike geographic proximity, atmospheric transport varies over the seasonal cycle. Recomputing the node ordering for every month would continuously change the recurrent scanning sequence, which disrupts the sequential semantics on which Mamba relies and could lead to unstable state evolution.

Therefore, we preserve the node ordering induced by the annual-mean transport graph while incorporating seasonal transport information through feature modulation. Since UTrack provides 12 monthly climatological moisture-transport templates, with the same calendar month sharing an identical 
graph across years, the annual-mean transport graph is constructed as
\begin{equation}
\bar A^{\text{trans}}
=
\frac{1}{12}
\sum_{m=1}^{12}A^{\text{trans}(m)},
\end{equation}
where $m$ denotes the calendar month. The resulting graph 
captures the dominant climatological moisture-transport 
structure and provides a stable ordering for spatial scanning. To preserve temporal adaptability without changing the scanning semantics, we modulate the node representations of the transport branch with the seasonal deviation of the transport graph,
\begin{align}
\Delta A^{\text{trans}(m)}
&=A^{\text{trans}(m)}-\bar A^{\text{trans}},\\
H'
&=H+\lambda
\left(\Delta A^{\text{trans}(m)}\right)^\top H,\label{eq:mod}
\end{align}
where $\lambda \in \mathbb{R}$ is a learnable modulation coefficient. During training and inference, $m$ corresponds to the latest observed calendar month in the input window. This modulation incorporates seasonal transport structure, while interannual climate variability is learned from the observed meteorological and vegetation inputs.

The modulated representations are processed by the transport-guided Mamba branch, whose ordering $\pi^{\text{trans}}$ is obtained as in the geographic branch with $\bar A^{\text{trans}}$ in place of $A^{\text{geo}}$.
Given the graph-guided ordering policy and branch-specific representations, both branches share the same selective state-space formulation
\begin{equation}
    H^{\text{branch}}=\pi^{-1}(\text{Mamba}(\pi(H^{\text{branch}}_{\text{in}}))),
\end{equation}
where the superscript $\text{branch}\in\{\text{geo,trans}\}$ indicates either the geographic or transport branch, and $\pi$ and $\pi^{-1}$ denote the node permutation and reverse permutation operations according to the ordering policy. For the geographic branch, $H^{\text{branch}}_{\text{in}}=H,\pi=\pi^{\text{geo}}$, while for the transport branch, $H^{\text{branch}}_{\text{in}}=H',\pi=\pi^{\text{trans}}$.
The two branches share the architecture but not the parameters.
\paragraph{Adaptive Dual-Path Routing}
Since the relative importance of the two branches varies across climate conditions, we adopt an input-dependent routing mechanism instead of fixed fusion weights. The fusion weight is computed as
\begin{equation}
\alpha=\sigma\!\left(f_{\text{gate}}([H_{\text{geo}},H_{\text{trans}}])\right),
\end{equation}
where $[\cdot,\cdot]$ denotes channel-wise concatenation,
$f_{\text{gate}}(\cdot)$ is a lightweight $1\times1$ convolution,
and $\alpha$ is the learned fusion map. The final representation is then obtained by
\begin{equation}
H_{\text{out}}=\alpha\odot H_{\text{geo}}+(1-\alpha)\odot H_{\text{trans}},
\end{equation}
where $\odot$ denotes element-wise multiplication. The fused representations are finally refined by a residual feed-forward network and projected to the target variables.

\subsection{Counterfactual Teleconnection Discovery}

Although accurate forecasting models can predict future climate states, they provide limited insight into how climate anomalies propagate across geographically distant regions. To transform a trained forecasting model into a scientific analysis framework, we perform counterfactual interventions in individual climate 
regions and quantify the model-implied directional responses across all other regions. Repeating this procedure over every source--target pair produces a global teleconnection map.

Given a trained model $f_\theta$, we add a perturbation $\delta_{s,g}$ to input variable $g$ in source region $s$ at every time step of the input window, keeping all other inputs and the model parameters unchanged. The directed teleconnection strength from $s$ to target region $r$ for target variable $d$ is the mean response over the $N$ test-period input windows:
\begin{equation}
\widehat{\mathcal T}_{s\rightarrow r}^{(g,d)}
=
\frac{1}{N\delta_{s,g}}
\sum_{k=1}^{N}
\left[
f_\theta(\widetilde X^{(k)})_{r,d}
-
f_\theta(X^{(k)})_{r,d}
\right],
\end{equation}
where $X^{(k)}$ and $\widetilde X^{(k)}$ denote the original and perturbed input windows, respectively. The resulting quantity measures the average prediction 
response in target region $r$ per unit perturbation of variable $g$ in source region $s$, thereby characterizing directional sensitivities encoded in the learned forecasting dynamics.

Since all climate variables are represented as monthly anomalies, the intervention magnitude is scaled to the natural variability of each variable:
\begin{equation}
\delta_{s,g}=0.5\sigma_{s,g}^{\mathrm{train}},\qquad
\sigma_{s,g}^{\mathrm{train}}
=\operatorname{std}(X_{s,\mathrm{train}}^{(g)}),
\end{equation}
where $X_{s,\mathrm{train}}^{(g)}$ denotes the historical observations of variable $g$ in source region $s$ over the training period. This scaling accounts for region- and variable-specific natural variability and reduces the risk of excessively large perturbations.

To facilitate comparisons across variables with different physical units, we further define a dimensionless standardized response:
\begin{equation}
R_{s\rightarrow r}^{(g,d)}
=
\frac{\delta_{s,g}}
{\sigma_{r,d}^{\mathrm{train}}}
\widehat{\mathcal T}_{s\rightarrow r}^{(g,d)},
\end{equation}
where $\sigma_{r,d}^{\mathrm{train}}$ is the training-period standard deviation of target variable $d$ in region $r$.

The resulting responses characterize model-implied directional sensitivities rather than formally identified physical causal effects, providing candidate teleconnection hypotheses that can be examined against independent observational references. Beyond pairwise teleconnection discovery, the proposed framework further supports cascading pathway analysis by replaying equivalent perturbations at candidate intermediate regions and examining the consistency of downstream responses. Such consistency supports the exploration of candidate intermediate pathways without establishing physical causal mediation. Further details are provided in the Appendix.

\section{Experiments}
\subsection{Experimental Setup}
\paragraph{Dataset}
We use monthly ERA5 reanalysis data \cite{hersbach2020era5}, including four-layer soil moisture (swvl1--4), soil temperature (stl1), precipitation (tp), solar radiation (ssrd), and historical T2M and VPD anomalies, together with GIMMS LAI \cite{sen_cao_2023_8281930}. All variables are aggregated over 46 IPCC AR6 land regions \cite{ipcc} for 1981--2021 and converted into monthly anomalies through detrending and climatology removal. UTrack \cite{tuinenburg2020high} provides 12 monthly climatological moisture-transport templates. We predict next-month T2M and VPD anomalies using chronological splits: 1981--2009 (training), 2010--2016 (validation), and 2017--2021 (testing).
\paragraph{Setup}
We compare ClimFlow with representative \mbox{GNN-,} Graph \mbox{Transformer-,} and Mamba-based baselines under identical data splits, inputs, targets, and evaluation protocols. Both physical graphs are provided to baselines supporting multiple graph inputs; otherwise, their original graph configurations are retained. Hyperparameters and early stopping (patience $=100$) are determined exclusively on the validation set, with dropout used to mitigate overfitting. Results are reported as means and standard deviations over five random seeds.
\subsection{Main Results}
\begin{table*}[!htbp]
\centering
\small
\setlength{\tabcolsep}{4pt}
\begin{tabular}{@{}lccccc@{}}
\toprule
\textbf{Model} & \textbf{MAE} $\downarrow$ & \textbf{RMSE} $\downarrow$ & \textbf{R$^2$ for T2M} $\uparrow$ & \textbf{R$^2$ for VPD} $\uparrow$ & \textbf{Type}\\
\midrule
GAT \cite{gat}         & $0.5516\pm 0.0031$ & $0.9378\pm0.0040$ & $-0.2168\pm0.0346$ & $-0.2447\pm0.0244$ & GNN
\\
GIN \cite{xu2018powerful}            &   $0.3113\pm0.0022$ & $0.5302\pm0.0037$ & $0.5350\pm0.0075$ & $0.6589\pm0.0045$ & GNN \\ 
TGCN \cite{zhao2019t}        & $0.5820\pm0.0046$ & $0.9758\pm0.0053$ & $-0.2584\pm0.0140$ & $-0.3963\pm0.0192$ & GNN \\
AGCRN \cite{bai2020adaptive}       & $0.2595\pm0.0008$ & $0.4626\pm0.0024$ & $0.6402\pm0.0066$ &$ 0.7443\pm0.0026$ & GNN \\
D2STGNN \cite{d2stgnn}     & $0.3125\pm0.0027$ & $0.5406\pm0.0065$ & $0.5210\pm0.0154$ & $0.6422\pm0.0117$ & GNN
\\
CoGNN \cite{finkelshtein2024cooperative} & $0.2950\pm0.0027$ & $0.5056\pm0.0057$ & $0.5645\pm0.0101$ & $0.6983\pm0.0074$ & GNN \\
HSTGNN \cite{wang2025hybrid}      & $0.3108\pm0.0058$ & $0.5147\pm0.0113$ & $0.5773\pm0.0247$ & $0.6673\pm0.0136$ & GNN \\
GraphGPS \cite{rampavsek2022recipe}   & $0.2617\pm0.0055$ & $0.4390\pm0.0100$ & $0.7032\pm0.0234$ & $0.7500\pm0.0098$ & Graph Transformer \\
NAGphormer \cite{chen2023nagphormer}   & $0.2822\pm0.0037$ & $0.4813\pm0.0041$ & $0.6171\pm0.0128$ & $0.7184\pm0.0111$ & Graph Transformer\\
STGformer \cite{wang2024stgformer}  & $0.3150\pm0.0005$ & $0.5424\pm0.0005$ & $0.4897\pm0.0015$ & $0.6589\pm0.0013$ & Graph Transformer \\
TGraphormer \cite{bai2025t}   & $0.2176\pm0.0015$ & $0.3691\pm0.0038$ & $0.8003\pm0.0057$ & $0.8160\pm0.0051$ & Graph Transformer \\
FairGP \cite{luo2025fairgp} & \underline{$0.2131\pm0.0036$} & \underline{$0.3490\pm0.0052$} & \underline{$0.8287\pm0.0127$} & \underline{$0.8295\pm0.0042$} & Graph Transformer \\
GraphMamba \cite{wang2024graph}  & $0.2515\pm0.0072$ & $0.4243\pm0.0087$ & $0.7058\pm0.0097$ & $0.7791\pm0.0108$ &  SSM-GNN \\
\midrule
\textbf{ClimFlow (ours)} & \textbf{$0.1604\pm0.0049$} & \textbf{$0.2766\pm0.0087$} & \textbf{$0.8840\pm0.0119$} & \textbf{$0.8996\pm0.0053$} & SSM-GNN \\
\bottomrule
\end{tabular}
\caption{\textbf{Comparison with baselines on T2M and VPD prediction.} Values are mean MAE/RMSE/$R^2$ over 5 random trials. Best and second-best scores are \textbf{bolded} and \underline{underlined}. Arrows $\uparrow$/$\downarrow$ indicate the direction of improvement.}
\label{result table}
\end{table*}
Table \ref{result table} summarizes the forecasting performance of all methods over 5 random seeds. ClimFlow consistently achieves the best results across all evaluation metrics, reducing MAE and RMSE to 0.16 and 0.28, respectively, and improving the $R^2$ scores to 0.88 for T2M and 0.90 for VPD. Compared with the strongest baseline, FairGP, ClimFlow increases the $R^2$ scores by 6.7\% for T2M and 8.5\% for VPD. Among the baselines, Graph Transformer-based methods generally outperform conventional GNNs, demonstrating the importance of modeling long-range spatial dependencies. 
\subsection{Ablation Studies}
We evaluate ClimFlow from three perspectives: the dual-graph architecture, graph-guided sequentialization, and adaptive graph fusion, with the results summarized in Table \ref{ablation}. Removing either physical branch substantially degrades the performance: excluding the geographic branch increases MAE by 46.0\%, while removing the atmospheric transport branch also leads to a marked performance decline, confirming that the two graph priors capture complementary interaction mechanisms. Sharing Mamba parameters across the two branches further reduces the average $R^2$ from 0.8918 to 0.7092, highlighting the importance of independent branch parameters. Replacing the proposed weighted-degree ordering with either the original node order or a random permutation lowers the average $R^2$ to 0.8088 and 0.8104, respectively, demonstrating the value of topology-aware serialization. BFS- and DFS-based orderings improve the average $R^2$ to 0.8376 and 0.8310, outperforming topology-agnostic alternatives but remaining inferior to the proposed ordering, while reversing the weighted-degree sequence (hubs last) reduces it to 0.7011. BFS and DFS are rooted at the highest-degree node and keep neighbours adjacent, so the useful structure is hub-first priority rather than neighbourhood preservation. Setting $\lambda=0$ in Eq.~(\ref{eq:mod}), with both branches and orderings kept, lowers the average $R^2$ to 0.8170, isolating the contribution of seasonal transport modulation. Finally, replacing the adaptive fusion gate with fixed or channel-wise fusion consistently degrades performance, confirming the benefit of dynamically balancing geographic and transport representations according to the current climate state. Overall, the dual-graph architecture, topology-aware sequentialization, and adaptive fusion make distinct yet complementary contributions to ClimFlow.
\begin{table}[t]
\centering
\small
\setlength{\tabcolsep}{4pt}
\begin{tabular}{@{}lccc@{}}
\toprule
\textbf{Variant} & \textbf{MAE} & \textbf{RMSE} & \textbf{Average R$^2$} \\
\midrule
ClimFlow (full)                     & \textbf{0.1604} & \textbf{0.2766} & \textbf{0.8918} \\
\midrule
w/o transport graph  & 0.2205 & 0.3679 & 0.8096 \\
w/o geographic graph  & 0.2342 & 0.4030 & 0.7674 \\
Shared Branches  & 0.2679 & 0.4520 & 0.7092 \\
\midrule
Original Node Order & 0.2016 & 0.3615 & 0.8088\\
Random Ordering    & 0.1979 & 0.3611 & 0.8104 \\
Reverse Ordering    & 0.2700 & 0.4605 & 0.7011 \\
BFS Ordering&0.1918&0.3391&0.8376\\
DFS Ordering&0.1901&0.3445&0.8310\\
\midrule
Fixed Gating  & 0.2007 & 0.3410 & 0.8374 \\
Per Channel Weight & 0.1977 & 0.3377 & 0.8374\\
\bottomrule
\end{tabular}
\caption{\textbf{Ablation study.} The experiments evaluate the contributions of the dual-graph architecture, node serialization strategy, and adaptive graph fusion.}
\label{ablation}
\end{table}
\subsection{Robustness}
We assess robustness to perturbation magnitude and variable coupling. Across $0.25\sigma$--$1.0\sigma$, response maps remain nearly unchanged, with minimum cross-scale Spearman correlations of $0.9997$ and $0.9995$ for Amazon-to-World and World-to-Amazon interactions. Covariance-consistent joint interventions also preserve regional rankings, yielding average Spearman correlations near $1.00$ and Top-$K$ overlaps of $94.0\%$ and $95.7\%$ for T2M and VPD. Although response magnitudes vary, the dominant directional pathways remain stable. Detailed results are provided in the Appendix.
\subsection{Parameter Randomization Analysis}
\begin{figure}
    \centering
    \includegraphics[width=1\linewidth]{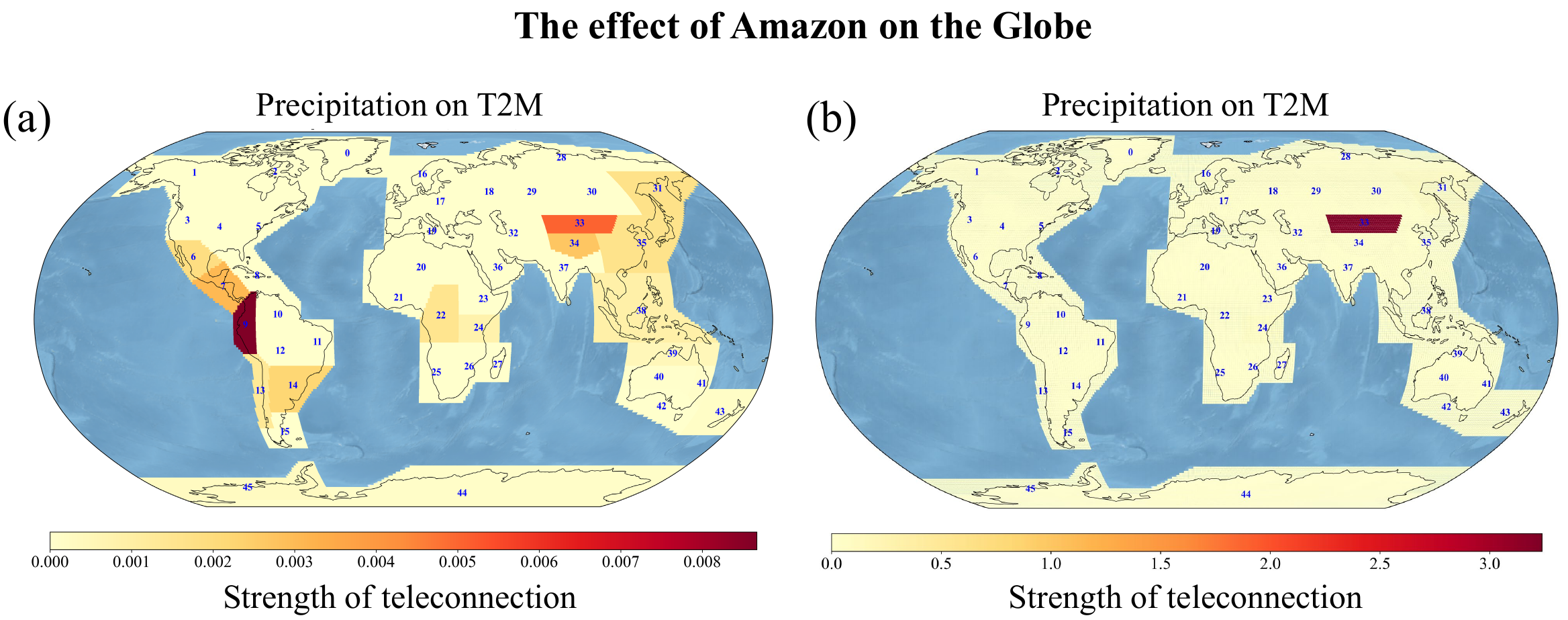}
    \caption{Comparison of teleconnection responses obtained using (a) the learned SSM parameters and (b) randomly initialized SSM parameters.}
    \label{random}
\end{figure}

Standard forecasting metrics assess predictive accuracy, but offer limited insights into how climate interactions are encoded in the model. We therefore perform a parameter-randomization analysis by reinitializing each learnable parameter group while keeping the others fixed, and measure the resulting degradation in test MAE across 10 random seeds (details in the Appendix). Randomizing the selective state-space parameters causes the largest performance drop, indicating that they primarily encode the learned climate dynamics. As shown in Figure \ref{random}, randomizing the SSM parameters largely removes long-range teleconnection patterns, while preserving the graph priors and the counterfactual intervention protocol. These results suggest that the identified teleconnection patterns are not determined by the graph priors alone, but also depend on the learned state-space dynamics.
\subsection{Comparison with Observational References}
We compare the standardized model responses with two observation-based references: lagged cross-correlation \cite{haugh1976checking} and PCMCI \cite{runge2019detecting}. For World-to-Amazon interactions, the T2M responses to soil-moisture perturbations (swvl1, swvl2) reach Spearman correlations of 0.637 and 0.611 with lagged cross-correlation, the strongest agreement among the variable pairs. For Amazon-to-World interactions, ClimFlow retrieves PCMCI-identified links with average precision lifts of 3.71$\times$ and 3.00$\times$ for T2M and VPD, respectively. These results demonstrate partial and variable-dependent agreement with observational references, supporting the potential of ClimFlow to generate scientifically relevant teleconnection hypotheses rather than establish physical causal effects. Further details are provided in the Appendix.
\subsection{Case Study: Directional Teleconnection of the Amazon and the Globe}
\begin{figure*}[ht]
        \centering
        \includegraphics[width=0.9\linewidth]{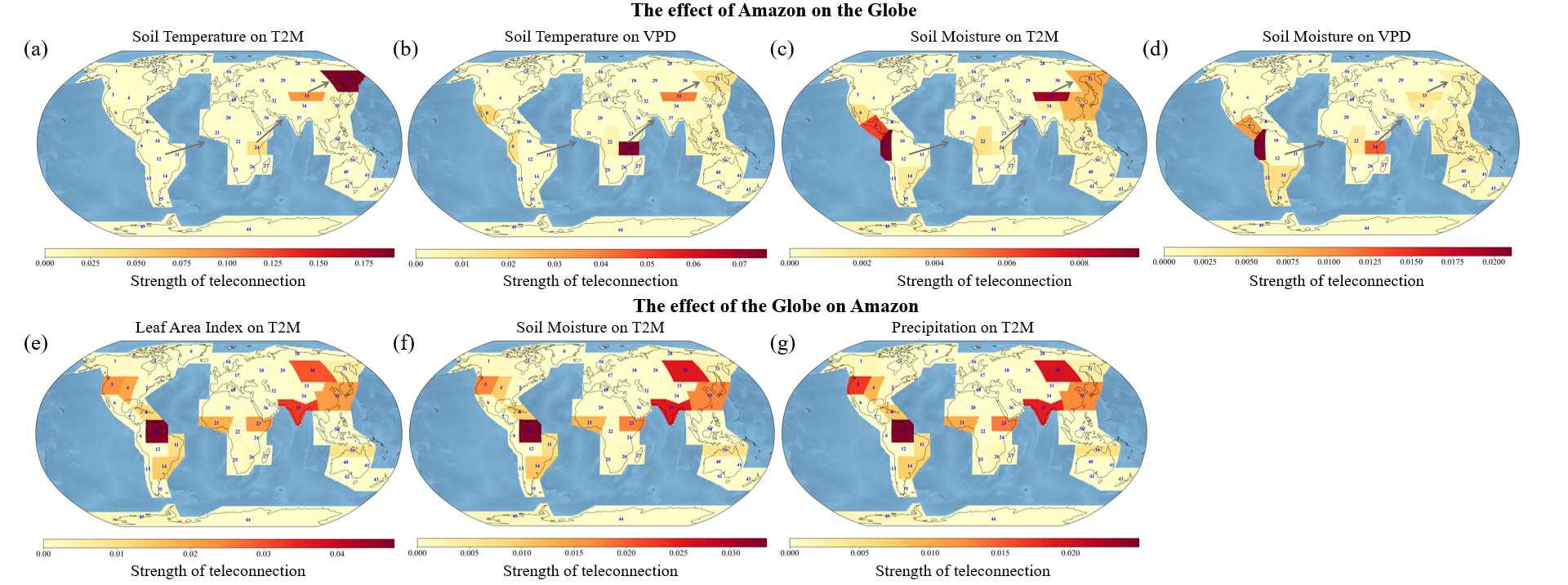}
        \caption{The averaged temporal teleconnection strength between the Amazon Rainforest Area and the Globe concerning different variables.}
        \label{gtarossby}
    \end{figure*}
\begin{figure}[!htbp]
\centering
\includegraphics[width=1\linewidth]{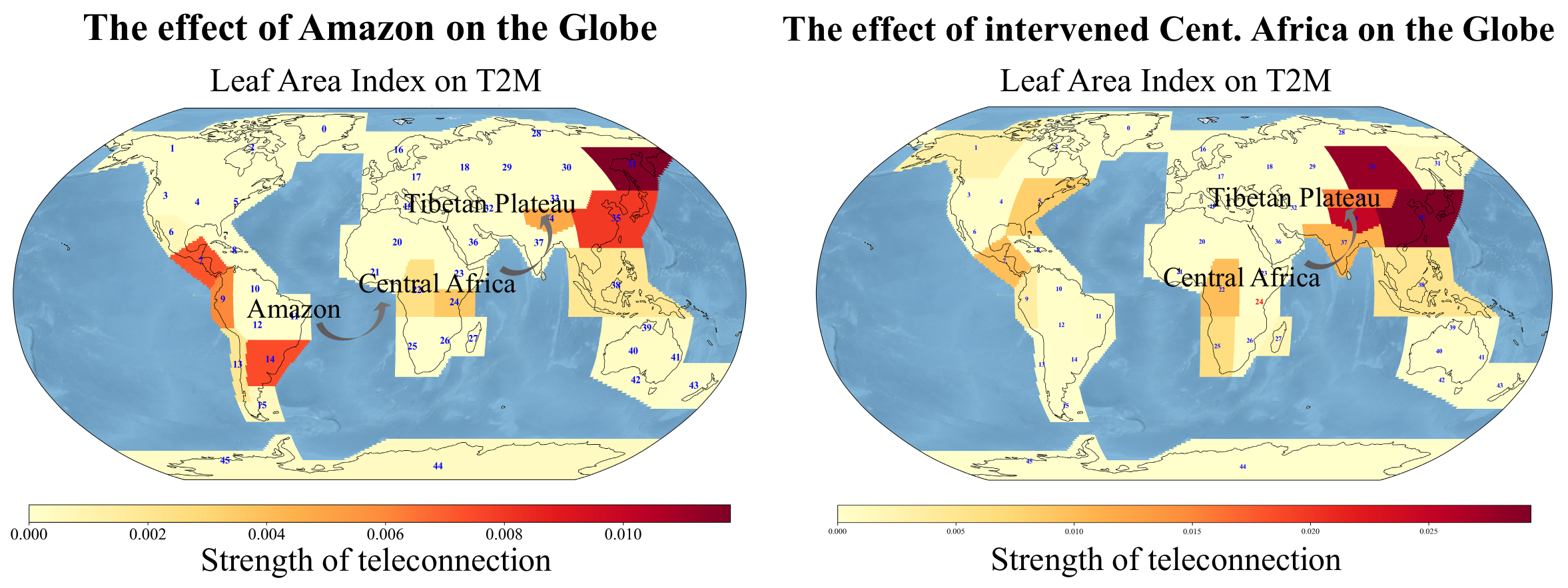}
    \caption{Cascading analysis for LAI. Left: global response to an LAI perturbation in the Amazon. Right: response when the equivalent perturbation is replayed at Central Africa, the candidate intermediate region towards the Tibetan Plateau.}
\label{am_tele}
\end{figure}
To investigate the interaction structure surrounding the Amazon rainforest, we perform bidirectional counterfactual interventions centered on the Amazon, a key regulator of the global hydrological cycle and land--atmosphere interactions. The T2M and VPD responses produce directed teleconnection maps between the Amazon and all other AR6 regions (additional results are provided in the Appendix). Our analysis leads to three key findings:
\begin{itemize}
    \item \textbf{Consistency with large-scale atmospheric propagation.} As shown in Figure \ref{gtarossby} (a)--(d), the discovered teleconnection patterns from Amazon to the Tibetan Plateau broadly follow the large-scale atmospheric circulation (i.e., Rossby wave trains and ENSO-related pathways), documented in previous climatological studies \cite{https://doi.org/10.1029/2025JD044430,WANG2025105093,zhang2023oceanic,liu2023teleconnections}. Beyond these known pathways, ClimFlow also identifies strong linkages involving the Bolivian High, East Asia, India, and the Amazon, in line with documented ENSO impacts on South America \cite{cai2020climate}; these remain model-implied hypotheses.
    \item \textbf{Shared land-atmosphere coupling across climate variables.} As can be found in Figure \ref{gtarossby} (e)--(g), perturbations of LAI, precipitation, and soil moisture produce remarkably similar spatial influence patterns. This consistency agrees with the well-established terrestrial moisture recycling mechanism, whereby precipitation in East Asia and central Africa supplies local soil moisture. Such similarity suggests that ClimFlow captures coherent precipitation-soil moisture-vegetation coupling \cite{https://doi.org/10.1029/2023WR034861} rather than variable-specific effects.
    \item \textbf{Potential of discovering cascaded teleconnections.} Figure \ref{am_tele} illustrates a representative teleconnection chain linking the Amazon rainforest and the Tibetan Plateau, through central Africa as an intermediate region. This pathway has been documented in climatological studies, in which signals from the Amazon propagate across Central Africa and modulate the Tibetan Plateau via large-scale atmospheric circulation \cite{liu2023teleconnections}. The left panel shows the original global response obtained by directly perturbing the Amazon region, while the right panel replays the response using an equivalent perturbation at Central Africa, for which the bounded search selected $\alpha^\ast=0.5$. These results suggest that the proposed framework can identify model-implied candidate intermediate pathways by examining the consistency of downstream responses under regional interventions.
\end{itemize}

\section{Conclusion}

We presented ClimFlow, a graph-guided state-space framework for climate forecasting and teleconnection discovery. By reformulating physically grounded graph priors as topology-aware ordering policies, ClimFlow enables selective state-space models to use geographic-proximity and moisture-transport priors within a unified framework. Extensive experiments on 46 IPCC AR6 land regions demonstrate its superior forecasting performance over representative GNN- and Transformer-based baselines. Beyond forecasting, we develop a model-based counterfactual analysis framework that transforms the trained model into an interpretable scientific tool. Its response maps are consistent with well-known teleconnections (e.g., Amazon–Tibetan Plateau linkages) and reveal shared remote land-atmosphere feedback and teleconnection patterns learned by the forecasting model. We hope this work will encourage future AI4Climate research to develop models that integrate predictive accuracy, physically grounded inductive biases, and scientific interpretability. Future work will extend the proposed framework to finer grid-level climate datasets and broader Earth system processes, enabling higher-resolution teleconnection discovery and improved understanding of multiscale climate interactions.

\section*{Acknowledgments}
This work was supported by the National Natural Science Foundation of China (Grant Nos. 62293502, 62233005, and U2441245), Shanghai Municipal Special Program for Basic Research on General AI Foundation Models (Grant No. 2025SHZDZX026D01), the European Union’s Horizon Europe research and innovation programme (Grant Agreement Nos. 101130544, ThinkingEarth and 101137682, AI4PEX), and the National Key Scientific and Technological Infrastructure project “Earth System Numerical Simulation Facility” (EarthLab) under Grant No. 2023-EL-ZD-000001. The computations in this research were performed using the CFFF platform of Fudan University. The views and opinions expressed are solely those of the authors and do not necessarily reflect those of the European Union. Neither the European Union nor the granting authority can be held responsible for them.

{\small
\bibliography{main}
}

\appendix
\setcounter{secnumdepth}{1} 
\section{Extended Related Work}
\subsection{Graph Learning for Climate Modeling}

Deep learning has substantially advanced weather and climate forecasting, with representative models such as Pangu-Weather \cite{bi2022pangu}, FourCastNet \cite{pathak2022fourcastnet}, and GraphCast \cite{lam2023learning} achieving remarkable performance on regular latitude–longitude grids. However, modeling the long-range interactions underlying climate teleconnections remains challenging. Graph neural networks (GNNs) naturally represent nonlocal climate relationships through graph structures \cite{wu2020comprehensive,gat,romanova2024gnn}, but their reliance on localized message passing makes them prone to over-squashing and information bottlenecks when capturing long-range dependencies \cite{alon2021bottleneck}. Graph Transformers mitigate this limitation through global self-attention \cite{yun2019graph,rampavsek2022recipe}, yet their quadratic computational complexity and relatively weak structural inductive bias hinder scalability to large climate graphs \cite{wu2023sgformer,ma2023graph}. More recently, state-space models such as Mamba \cite{gu2023mamba} have emerged as an efficient alternative for long-range sequence modeling. Although several graph Mamba variants have been proposed \cite{wang2025mamba,patro2024simba}, they are designed for general graph representation learning and do not explicitly incorporate the physical interaction mechanisms underlying climate teleconnections. Consequently, existing methods remain limited in jointly achieving efficient long-range modeling and physically grounded learning of climate interactions \cite{wang2024graph}.

\subsection{Teleconnection Discovery in Climate Modeling}
Teleconnections are long-range interactions that couple geographically distant climate and land surface variables and are fundamental to understanding regional climate variability and extreme events \cite{liu2023teleconnections,hu2025asian}. Early studies relied on statistical dependency measures, including Pearson correlation \cite{martinez2021precipitation}, lagged correlation \cite{rieger2021lagged}, and climate networks \cite{steinhaeuser2012multivariate,kawale2013graph}, to recover canonical teleconnection patterns from observations. These measures do not resolve the direction of an interaction or separate direct links from common drivers. Causal discovery addresses this through constraint-based graphical models \cite{ebert2012causal}, Granger causality \cite{silva2021detecting}, and PCMCI \cite{runge2015identifying,runge2019detecting,chauhan2024global}, which control for autocorrelation and recover lagged dependencies under their identification assumptions, and related work infers directional or time-varying connectivity \cite{li2021tropical}. Event-synchronization networks characterize long-range dependencies among extreme events \cite{boers2019complex,cai2026global}. All of these approaches analyze observations. ClimFlow asks a different question: how the prediction of a trained forecasting model in one region changes when an input variable in another region is perturbed. The resulting responses are model-implied directional sensitivities, which we compare against lagged correlation and PCMCI in the section on independent validation.
\subsection{State Space Models for Sequence Modeling}

State space models (SSMs) have recently emerged as a powerful alternative to attention for long-sequence modeling. The Structured State Space (S4) model \cite{gu2021efficiently} demonstrated that SSMs can model long-range dependencies with linear computational complexity. Mamba \cite{gu2023mamba} introduced a selective-scan mechanism that makes the SSM parameters data-dependent, thereby achieving transformer-quality modeling while maintaining linear scaling. Mamba-based models have proven to be efficient alternatives to attention, improving the efficiency and scalability of SSMs through reparameterization. Subsequent work has extended Mamba to vision \cite{zhu2024vision,liu2024vmamba}, graphs \cite{wang2024graph}, and spatio-temporal data \cite{yuan2024st}.  

Existing graph Mamba methods extend Mamba to graph-structured data through graph serialization or topology-aware node ordering, primarily targeting graph representation learning and prediction. Also, some of the multidimensional Mamba models investigate scan strategies such as raster, zigzag, and multi-directional traversals to improve spatial modeling in vision tasks. In contrast, our work derives the scanning order from physical climate graphs, enabling recurrent state propagation to follow domain-specific interaction priors rather than predefined geometric scanning patterns. These priors provide meaningful inductive biases for spatial traversal, while the state-space model learns the underlying climate interaction dynamics, enabling efficient long-range modeling without sacrificing physical interpretability.

\subsection{Counterfactual and Causal Methods for Model Interpretation}

Explainability aims to reveal a model's decision-making process and provide meaningful insights into how predictions are generated \cite{arsenault2025survey}. Most existing explainability methods, however, are developed for independent and identically distributed (i.i.d.) data and may produce misleading interpretations when applied to spatio-temporal systems with strong spatial and temporal dependencies. Motivated by the principle that ``correlation does not imply causation'', causality-inspired methods have recently attracted increasing attention in data mining \cite{zhang2025caformer,zhang2025causal}. Among them, counterfactual reasoning has emerged as an effective paradigm by answering ``what-if'' questions through hypothetical interventions, thereby improving model interpretability and robustness \cite{wang2024rcfr,wang2025effective}. In time series analysis, counterfactual methods typically perturb historical observations to quantify how changes in specific variables or events alter the subsequent system evolution \cite{hao2023timetuner}.

In climate science, causal analysis has primarily focused on recovering interaction structures from observational data. Representative approaches include the constraint-based PCMCI algorithm \cite{runge2019detecting} and Granger causality analysis \cite{samarasinghe2020causality}, both of which infer dependencies under specific assumptions about the underlying data-generating process. In contrast, our framework does not seek to recover a causal graph from observations. Instead, we treat a trained forecasting model as a surrogate climate simulator and perform structured counterfactual interventions on its inputs. The resulting counterfactual responses quantify the directed influence encoded by the learned model, producing a complete directed interaction matrix for any climate variable of interest without requiring explicit causal graph estimation.
\section{Construction of the Two Prior Graphs}
\paragraph{Geographic Distance Graph}
Climate variability is strongly influenced by geographical interactions, where neighboring regions often share similar land-surface conditions, atmospheric states, and energy exchange processes. To characterize such distance dependencies, we construct a distance-based graph that encodes geographical proximity among different land regions defined in IPCC AR6 \cite{ipcc}.

Specifically, each region is represented by its geographical centroid $c_i=(\phi_i,\lambda_i)$, where $\phi_i$ and $\lambda_i$ denote latitude and longitude, respectively. The pairwise geographical distance between regions $i$ and $j$ is computed using the Haversine great-circle distance
\begin{equation}\small
    d_{ij}=2R \arcsin\left(\sqrt{\sin^2\frac{\phi_i-\phi_j}{2}+\cos\phi_i\cos\phi_j
\sin^2\frac{\lambda_i-\lambda_j}{2}}\right),
\end{equation}
where $R$ is the Earth's radius. The resulting distance matrix is transformed into a similarity graph through a Gaussian kernel $A^{\text{geo}}_{ij}=\exp\left(-\frac{d_{ij}^{2}}{2\sigma^{2}}\right)$, where $\sigma$ controls the spatial decay rate. This graph assigns larger weights to geographically neighboring regions.
\paragraph{Atmospheric Transport Graph}
Geographical proximity alone is insufficient for describing climate teleconnections, as distant regions may remain strongly coupled through large-scale atmospheric circulation and moisture transport. To capture such long-range dependencies, we construct a seasonally varying transport graph based on the UTrack moisture-tracking dataset \cite{tuinenburg2020high}, which provides 12 monthly climatological estimates of the evaporation sources contributing to precipitation at target locations.

Let $T_m(s,t)$ denote the fraction of precipitation at location $t$ originating from evaporation at grid cell $s$ during month $m$. For each AR6 region $j$, we evaluate the contribution field at its geographical center $c_j$,
\begin{equation}
    U_j^{(m)}(s)=T_m(s,c_j).
\end{equation}
To aggregate grid-level information into region-level interactions, we introduce a region mask $M_i(s)$ and an area correction weight $w(s)=\cos(\phi_s)$ to account for unequal grid-cell areas across latitudes. The monthly teleconnection strength from region $i$ to region $j$ is then computed as
\begin{equation}
    A_{ij}^{(m)}=\frac{\sum_s M_i(s)w(s)U_j^{(m)}(s)}{\sum_s M_i(s)w(s)}.
\end{equation}
The resulting matrix quantifies the contribution of moisture originating from region $i$ to precipitation in region $j$. Unlike the geographic graph, this transport graph is directional, asymmetric, and seasonally varying; because the UTrack fields are monthly climatologies, a given calendar month has the same graph in every year.

The two graph priors are complementary: the geographic graph encodes proximity, whereas the transport graph encodes seasonal moisture transport between distant regions. Each graph guides the scan order of one branch, as described in the main text.
\section{Experimental Details}
All experiments are implemented in PyTorch and conducted on a single NVIDIA A40 GPU. We use the Adam optimizer with an initial learning rate selected from $\{10^{-3},\,5\times10^{-4}\}$, batch size selected from $\{16,\,32,\,64\}$, and dropout selected from $\{0.1,\,0.3\}$. All hyperparameters are selected exclusively using the validation set. The data are chronologically split into training (1981--2009), validation (2010--2016), and test (2017--2021) sets. The test set is never used for hyperparameter tuning, model selection, or early stopping.

Unless otherwise specified, the proposed model uses a hidden dimension of $D=256$, a state dimension of $d_{\mathrm{state}}=16$, and two Mamba layers, and is trained for up to $500$ epochs with an early-stopping patience of $100$. We preserve the original architecture of each baseline rather than introducing model-specific modifications to accommodate additional graph inputs. Non-graph baselines use only the original climate variables. We report MAE, RMSE, and $R^2$ for T2M and VPD individually, as well as their averages. All competing methods are trained under the same optimization protocol with identical data splits, validation strategy, and early-stopping criterion.
\section{Experimental Results}
Table~\ref{result table ext} extends the main comparison with a more recent model, T3former \cite{uddin2026t3former}. ClimFlow remains the best model on all metrics.
\begin{table*}[!htbp]
\centering
\caption{\textbf{Comparison with baselines on T2M and VPD prediction.} Values are mean MAE/RMSE/$R^2$ over 5 random trials. Best and second-best scores are \textbf{bolded} and \underline{underlined}. Arrows $\uparrow$/$\downarrow$ indicate the direction of improvement.}
\label{result table ext}
\scriptsize
\begin{tabular}{@{}lccccc@{}}
\toprule
\textbf{Model} & \textbf{MAE} $\downarrow$ & \textbf{RMSE} $\downarrow$ & \textbf{R$^2$ for T2M} $\uparrow$ & \textbf{R$^2$ for VPD} $\uparrow$ & \textbf{Type}\\
\midrule
GAT \cite{gat}         & $0.5516\pm 0.0031$ & $0.9378\pm0.0040$ & $-0.2168\pm0.0346$ & $-0.2447\pm0.0244$ & GNN
\\
GIN \cite{xu2018powerful}            &   $0.3113\pm0.0022$ & $0.5302\pm0.0037$ & $0.5350\pm0.0075$ & $0.6589\pm0.0045$ & GNN \\ 
TGCN \cite{zhao2019t}        & $0.5820\pm0.0046$ & $0.9758\pm0.0053$ & $-0.2584\pm0.0140$ & $-0.3963\pm0.0192$ & GNN \\
AGCRN \cite{bai2020adaptive}       & $0.2595\pm0.0008$ & $0.4626\pm0.0024$ & $0.6402\pm0.0066$ &$ 0.7443\pm0.0026$ & GNN \\
D2STGNN \cite{d2stgnn}     & $0.3125\pm0.0027$ & $0.5406\pm0.0065$ & $0.5210\pm0.0154$ & $0.6422\pm0.0117$ & GNN
\\
CoGNN \cite{finkelshtein2024cooperative} & $0.2950\pm0.0027$ & $0.5056\pm0.0057$ & $0.5645\pm0.0101$ & $0.6983\pm0.0074$ & GNN \\
HSTGNN \cite{wang2025hybrid}      & $0.3108\pm0.0058$ & $0.5147\pm0.0113$ & $0.5773\pm0.0247$ & $0.6673\pm0.0136$ & GNN \\
GraphGPS \cite{rampavsek2022recipe}   & $0.2617\pm0.0055$ & $0.4390\pm0.0100$ & $0.7032\pm0.0234$ & $0.7500\pm0.0098$ & Graph Transformer \\
NAGphormer \cite{chen2023nagphormer}   & $0.2822\pm0.0037$ & $0.4813\pm0.0041$ & $0.6171\pm0.0128$ & $0.7184\pm0.0111$ & Graph Transformer\\
STGformer \cite{wang2024stgformer}  & $0.3150\pm0.0005$ & $0.5424\pm0.0005$ & $0.4897\pm0.0015$ & $0.6589\pm0.0013$ & Graph Transformer \\
TGraphormer \cite{bai2025t}   & $0.2176\pm0.0015$ & $0.3691\pm0.0038$ & $0.8003\pm0.0057$ & $0.8160\pm0.0051$ & Graph Transformer \\
FairGP \cite{luo2025fairgp} & \underline{$0.2131\pm0.0036$} & \underline{$0.3490\pm0.0052$} & \underline{$0.8287\pm0.0127$} & \underline{$0.8295\pm0.0042$} & Graph Transformer \\
GraphMamba \cite{wang2024graph}  & $0.2515\pm0.0072$ & $0.4243\pm0.0087$ & $0.7058\pm0.0097$ & $0.7791\pm0.0108$ &  SSM-GNN \\
T3former \cite{uddin2026t3former}&$0.2897\pm0.0023$&$0.5058\pm0.0016$&$0.5560\pm0.0023$&$0.7035\pm0.0011$&GNN+Transformer\\
\midrule
\textbf{ClimFlow (ours)} & \textbf{$0.1604\pm0.0049$} & \textbf{$0.2766\pm0.0087$} & \textbf{$0.8840\pm0.0119$} & \textbf{$0.8996\pm0.0053$} & SSM-GNN \\
\bottomrule
\end{tabular}
\end{table*}

\section{Ablation Details}
Each variant in the ablation table of the main text changes one component of the full model, with data, splits, seeds, and training protocol fixed.

\paragraph{Node orderings}
\emph{Weighted degree} (ours) sorts the regions by descending weighted degree, computed separately for the geographic and transport graphs. \emph{Original} keeps the native order of the 46 IPCC AR6 regions. \emph{Random} applies a random permutation. \emph{BFS} and \emph{DFS} traverse the graph starting from the node with the highest binary (unweighted) degree. \emph{Reverse} scans the weighted-degree order from last to first. BFS and DFS keep neighboring regions adjacent in the sequence, yet reach a lower average $R^2$ (0.8376 and 0.8310) than the weighted-degree order (0.8918). Reversing that order, so that the most connected regions are scanned last, lowers it to 0.7011. We therefore read the weighted-degree ordering as a hub-first priority: later regions read a state already conditioned on the most connected regions. The scan order is not meant to trace geographic neighborhoods or individual transport paths.

\paragraph{Transport modulation}
To isolate the seasonal modulation of the transport branch, we keep both branches, their orderings, and the fusion gate, and set $\lambda=0$ in the modulation equation of the main text. The average $R^2$ drops from 0.8918 to 0.8170.
\section{Complexity Analysis}

We compare the computational efficiency of ClimFlow with the baseline
models in terms of parameter count and empirical training time. All
runtime measurements are obtained under the same hardware and software
environment to ensure comparability.

As shown in Table \ref{complexity}, ClimFlow contains 1.44 million
parameters, which is comparable to most Graph Transformer baselines and
substantially smaller than AGCRN and HSTGNN. Its training time is higher
than that of conventional GNNs and Graph Transformers because ClimFlow
uses two independently parameterized Mamba branches, one guided by the
geographic graph and one by the transport graph. Nevertheless, the
additional cost remains moderate. ClimFlow also avoids global pairwise attention and performs spatial
modeling through graph-guided sequential scans. Although the current
dataset contains only 46 regions and therefore yields relatively modest
runtime differences, this design is expected to be more advantageous
when extending the framework to finer regional partitions or grid-level
climate modeling. The results in Table \ref{complexity} should therefore
be interpreted as comparisons of practical model capacity and training
cost rather than theoretical asymptotic complexity.
\begin{table}[htbp]
\centering
\caption{Comparison of model size and empirical training time.}
\label{complexity}
\small
\begin{tabular}{lcc}
\toprule
\textbf{Model} & \textbf{Parameters (M)} & \textbf{Training time (s)}\\
\midrule
GAT         & 0.14 &0.22 \\
GIN         & 0.21 &0.21\\
TGCN        & 0.21 &0.24\\
CoGNN       & 1.19 &0.47\\
NAGphormer  & 1.26 &0.54\\
D2STGNN     & 1.25 &0.29\\
STGformer   & 1.53 &0.45\\
GraphGPS    & 1.60 &0.48\\
TGraphormer & 1.61 &0.45\\
FairGP      & 1.75 &0.58\\
AGCRN       & 6.01 &0.46\\
HSTGNN      & 5.47 &0.72\\
GraphMamba  & 0.76 & 1.55\\
\midrule
\textbf{ClimFlow} & \textbf{1.44} & 1.97\\
\bottomrule
\end{tabular}
\end{table}
\section{Parameter Randomization Analysis}

Standard forecasting metrics quantify predictive accuracy but do not
reveal which components of the selective state-space model are
responsible for the learned climate dynamics. We therefore conduct a
parameter-randomization analysis as a model-lesion test, examining how
forecasting performance and the resulting teleconnection maps change
when different parameter groups are replaced with random
initializations.

Each Mamba SSM block can be described by
\begin{align}
h_t &= \bar{A}_t \odot h_{t-1}
      + \bar{B}_t \odot x'_t, \\
y_t &= C_t^{\top} h_t + D \odot x'_t, \\
\mathrm{out}_t &= y_t \odot z_t,
\end{align}
where $\bar{A}_t$ and $\bar{B}_t$ denote the discretized state-space
parameters, $C_t$ is the state readout, $D$ is the skip parameter, and
$x'_t$ and $z_t$ denote the projected input and gating features,
respectively. Following their functional roles, we examine the state
transition parameters $A$, the skip parameters $D$, the selective
projections associated with $B$ and $C$, and the input and gating
projections associated with $x'$ and $z$.

For each parameter group, we replace the corresponding learned weights
in all Mamba blocks with independently initialized random weights,
while keeping all remaining model components fixed. The randomized
models are evaluated directly without retraining. We repeat each
randomization experiment using $K=10$ random seeds and report the mean
test MAE.

\begin{figure}[!htbp]
    \centering
    \includegraphics[width=\linewidth]{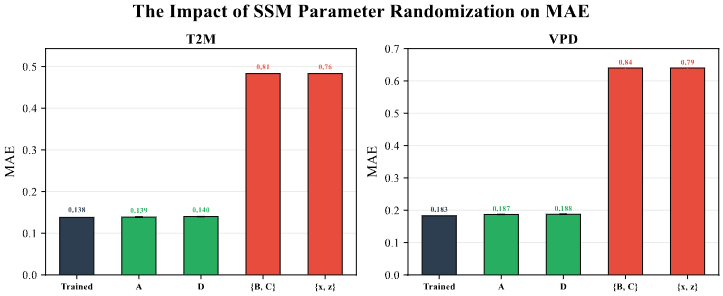}
    \caption{Effect of randomizing different Mamba parameter groups on
    the test MAE for T2M and VPD. Results are averaged over 10 random
    initializations.}
    \label{fig:param_randomization}
\end{figure}

As shown in Figure~\ref{fig:param_randomization}, randomizing the
selective projections associated with $B$ and $C$ causes the largest
performance degradation. The MAE increases from 0.138 to approximately
0.81 for T2M and from 0.183 to approximately 0.84 for VPD. Randomizing
the input and gating projections associated with $x'$ and $z$ also
substantially increases the MAE, to approximately 0.76 for T2M and
0.79 for VPD. In contrast, randomizing $A$ or $D$ produces considerably
smaller changes. These results indicate that the input-dependent
selective projections and gating components play a central role in the
forecasting behavior learned by ClimFlow.

\begin{figure}[!htbp]
    \centering
    \includegraphics[width=\linewidth]{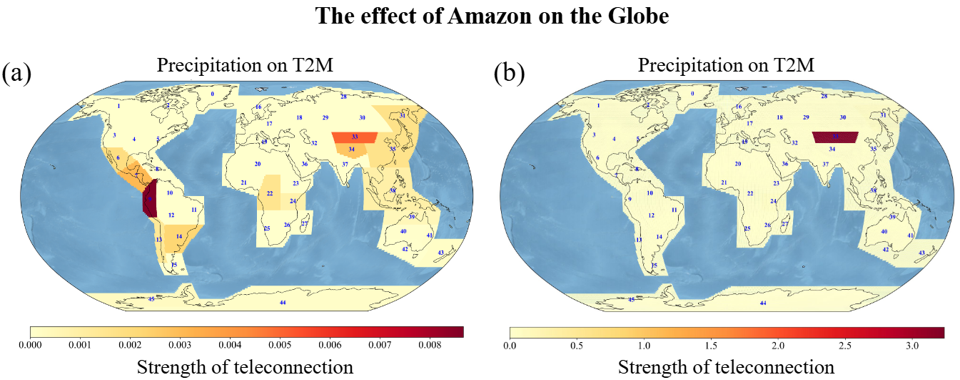}
    \caption{Counterfactual teleconnection responses obtained using
    (a) the trained SSM parameters and (b) randomized SSM parameters.
    Randomizing the learned state-space parameters substantially
    weakens the long-range response patterns while preserving the graph
    priors and counterfactual intervention protocol.}
    \label{fig:randomized_teleconnections}
\end{figure}

We next examine whether the model-implied teleconnection patterns also
depend on the learned SSM parameters. We compare the counterfactual
response maps produced by the trained model with those obtained after
randomizing the SSM parameters, while keeping the graph priors, input
data, and intervention protocol unchanged. As shown in
Figure~\ref{fig:randomized_teleconnections}, parameter randomization
substantially weakens the prominent long-range response patterns,
including the Amazon-to-East-Asia responses observed in the trained
model. Because the physical graph priors and counterfactual procedure
are unchanged, this comparison suggests that the identified
teleconnection patterns are not determined by the graph priors alone,
but depend substantially on the dynamics learned by the selective
state-space model. This experiment should be interpreted as a
parameter-dependence sanity check rather than as independent physical
validation of the discovered teleconnections.

\section{Robustness to Intervention Magnitude}
We examine whether the discovered teleconnection patterns depend on the
magnitude of the counterfactual perturbation. Specifically, we repeat the
single-variable interventions using
$\eta\in\{0.25,0.50,0.75,1.00\}$, where
$\delta_{s,g}=\eta\sigma_{s,g}$. For each climate variable, we compare
the response maps obtained at all pairs of intervention scales using
Spearman rank correlation. We report the minimum pairwise correlation
across scales as a conservative measure of spatial stability:
\begin{equation}
\rho_{\min}^{(g)}
=
\min_{\eta_i\neq\eta_j}
\operatorname{Spearman}
\left(
\mathbf{t}_{\eta_i}^{(g)},
\mathbf{t}_{\eta_j}^{(g)}
\right).
\end{equation}
The analysis is performed separately for the Amazon-to-World
(A$\rightarrow$W) and World-to-Amazon (W$\rightarrow$A) directions.
\begin{table}[t]
\centering
\caption{
Cross-scale stability of the counterfactual response maps. Each entry
reports the minimum pairwise Spearman correlation among interventions
of $0.25\sigma$, $0.50\sigma$, $0.75\sigma$, and $1.00\sigma$.
}
\label{tab:cross_scale}
\begin{tabular}{lcc}
\toprule
Primary Variable
& A$\rightarrow$W $\rho_{\min}$
& W$\rightarrow$A $\rho_{\min}$ \\
\midrule
Temperature       & 1.0000 & 1.0000 \\
VPD               & 0.9998 & 0.9997 \\
Precipitation     & 1.0000 & 0.9996 \\
Solar Radiation   & 1.0000 & 0.9999 \\
Soil Moisture     & 0.9997 & 0.9995 \\
\midrule
Minimum           & 0.9997 & 0.9995 \\
Mean              & 0.9999 & 0.9997 \\
\bottomrule
\end{tabular}
\end{table}
\begin{table}[t]
\centering
\caption{
Directional asymmetry between Amazon-to-World and World-to-Amazon
response maps at different intervention scales. Lower correlations
indicate more distinct outgoing and incoming regional rankings.
}
\label{tab:a2w_vs_w2a}
\begin{tabular}{lccccc}
\toprule
Primary Variable
& $0.25\sigma$
& $0.50\sigma$
& $0.75\sigma$
& $1.00\sigma$
& Mean \\
\midrule
Temperature       & -0.220 & -0.220 & -0.220 & -0.220 & -0.220 \\
VPD               & -0.220 & -0.220 & -0.216 & -0.216 & -0.218 \\
Precipitation     & -0.210 & -0.211 & -0.211 & -0.211 & -0.211 \\
Solar Radiation   & -0.222 & -0.222 & -0.222 & -0.221 & -0.222 \\
Soil Moisture     & -0.214 & -0.219 & -0.212 & -0.210 & -0.214 \\
\midrule
Mean              & -0.217 & -0.218 & -0.216 & -0.216 & -0.217 \\
\bottomrule
\end{tabular}
\end{table}
\paragraph{Results}
As shown in Table~\ref{tab:cross_scale}, the counterfactual response
maps are highly stable across intervention magnitudes. The minimum
cross-scale Spearman correlations are $0.9997$ for
A$\rightarrow$W and $0.9995$ for W$\rightarrow$A, indicating that
perturbations from $0.25\sigma$ to $1.00\sigma$ recover nearly identical
regional response rankings. Thus, changing the intervention magnitude
primarily affects the response amplitude rather than the dominant
spatial organization of the discovered teleconnections.

Table~\ref{tab:a2w_vs_w2a} further shows that this stability does not
arise from symmetric responses in the two directions. The correlation
between the A$\rightarrow$W and W$\rightarrow$A maps remains consistently
negative and weak, with an average value of approximately $-0.217$
across intervention scales. This indicates that regions strongly
affected by Amazon perturbations are generally different from those
that exert the strongest model-implied influence on the Amazon. The
near-constant correlations across scales further demonstrate that this
directional asymmetry is not sensitive to the selected perturbation
magnitude.

Overall, the results show that the spatial structure and directionality
of the discovered teleconnections are robust over a broad range of
intervention magnitudes, although their absolute response strengths may
vary with the perturbation scale.
\section{Robustness to Physically Coupled Interventions}

The counterfactual analysis in the main manuscript perturbs one climate
variable at a time while holding all remaining inputs fixed. This
controlled design isolates the model-implied sensitivity associated with
an individual variable. However, because land--atmosphere variables are
strongly coupled, such an isolated perturbation does not necessarily
correspond to a physically realizable multivariate climate state. We
therefore examine whether the discovered teleconnection pathways remain
stable under covariance-consistent joint interventions.

\paragraph{Covariance-consistent intervention}
For a primary intervention variable $g$ in source region $s$, we retain
the intervention magnitude used in the main analysis,
\begin{equation}
\delta_{s,g}
=
\eta \sigma_{s,g}^{\mathrm{train}},
\end{equation}
where $\eta=0.5$ by default and $\sigma_{s,g}^{\mathrm{train}}$ is the
standard deviation of variable $g$ in region $s$, estimated exclusively
from the training period. For another variable $k$ in the same source
region, its accompanying perturbation is determined by the regional
training-period covariance:
\begin{equation}
\delta_{s,k}^{(g)}
=
\frac{
\operatorname{Cov}_{\mathrm{train}}
\left(X_s^{(k)},X_s^{(g)}\right)
}{
\operatorname{Var}_{\mathrm{train}}
\left(X_s^{(g)}\right)
}
\delta_{s,g}.
\label{eq:joint_delta}
\end{equation}
This expression corresponds to the locally expected linear change in
variable $k$ associated with a change in the primary variable $g$.
Only variables satisfying
\begin{equation}
\left|
\operatorname{Corr}_{\mathrm{train}}
\left(X_s^{(k)},X_s^{(g)}\right)
\right|
\geq \tau
\end{equation}
are jointly adjusted, where $\tau$ is the correlation threshold. All
covariance statistics are estimated from the training period, and no
test-period information is used to construct the intervention.

For each test input window, the primary variable and its selected coupled
variables are perturbed simultaneously at the same source region and
temporal positions as in the original single-variable intervention. All
other regions, variables, and input values remain unchanged. The joint
intervention can therefore be written as
\begin{equation}
do\!\left(
X_s^{(g)} := X_s^{(g)}+\delta_{s,g},
\left\{
X_s^{(k)} := X_s^{(k)}+\delta_{s,k}^{(g)}
\right\}_{k\in\mathcal C_{s,g}}
\right),
\end{equation}
where
\begin{equation}
\mathcal C_{s,g}
=
\left\{
k\neq g:
\left|
\operatorname{Corr}_{\mathrm{train}}
\left(X_s^{(k)},X_s^{(g)}\right)
\right|
\geq\tau
\right\}
\end{equation}
denotes the set of coupled variables. To remain directly comparable with
the single-variable analysis, the resulting response is normalized by
the primary perturbation magnitude $\delta_{s,g}$.

\paragraph{Robustness metrics}
For each source region $s$, primary variable $g$, and prediction target
$y\in\{\mathrm{T2M},\mathrm{VPD}\}$, let
\begin{equation}
\mathbf{t}_{s,g}^{\mathrm{single},y}
=
\left[
\mathcal T_{s\rightarrow r}^{\mathrm{single},(g),y}
\right]_{r\neq s}
\end{equation}
and
\begin{equation}
\mathbf{t}_{s,g}^{\mathrm{joint},y}
=
\left[
\mathcal T_{s\rightarrow r}^{\mathrm{joint},(g),y}
\right]_{r\neq s}
\end{equation}
denote the spatial response maps obtained from the single-variable and
joint interventions, respectively. We evaluate their consistency using
three complementary metrics.

First, Spearman rank correlation measures whether the regional response
ranking is preserved:
\begin{equation}
\rho_{s,g}^{(y)}
=
\operatorname{Spearman}
\left(
\mathbf{t}_{s,g}^{\mathrm{single},y},
\mathbf{t}_{s,g}^{\mathrm{joint},y}
\right).
\end{equation}

Second, Top-$K$ overlap evaluates whether the most responsive regions
remain unchanged:
\begin{equation}
\operatorname{Overlap}_{s,g}^{(y)}
=
\frac{
\left|
\operatorname{TopK}
\left(\mathbf{t}_{s,g}^{\mathrm{single},y}\right)
\cap
\operatorname{TopK}
\left(\mathbf{t}_{s,g}^{\mathrm{joint},y}\right)
\right|
}{K}.
\end{equation}

Finally, the relative amplitude change quantifies the change in the
overall response magnitude:
\begin{equation}
\Delta_{\mathrm{amp},s,g}^{(y)}
=
\frac{
\left|
\left\|
\mathbf{t}_{s,g}^{\mathrm{joint},y}
\right\|_1
-
\left\|
\mathbf{t}_{s,g}^{\mathrm{single},y}
\right\|_1
\right|
}{
\left\|
\mathbf{t}_{s,g}^{\mathrm{single},y}
\right\|_1+\epsilon
}
\times 100\%.
\end{equation}
All metrics are first computed for each source region and then averaged
over the 46 source regions.

\begin{table*}[htbp]
\centering
\caption{
Robustness of the discovered teleconnection maps under
covariance-consistent joint interventions. Spearman correlation and
Top-$K$ overlap measure the consistency of the spatial response
structure, while amplitude change measures the variation in overall
response strength. Results are averaged over all source regions.
}
\label{tab:joint_intervention}
\resizebox{\linewidth}{!}{
\begin{tabular}{lcccccc}
\toprule
& \multicolumn{3}{c}{T2M Response}
& \multicolumn{3}{c}{VPD Response} \\
\cmidrule(lr){2-4}
\cmidrule(lr){5-7}
Primary Variable
& Spearman $\rho$ $\uparrow$
& Top-$K$ Overlap $\uparrow$
& Amp. Change (\%) $\downarrow$
& Spearman $\rho$ $\uparrow$
& Top-$K$ Overlap $\uparrow$
& Amp. Change (\%) $\downarrow$ \\
\midrule
Temperature     & 1.00 & 92.2\% &   29.9\% & 1.00 & 95.7\% &   18.1\% \\
VPD             & 1.00 & 92.2\% &  20.6\% & 1.00 & 93.0\% &  12.3\% \\
Soil Moisture   & 0.99 & 94.3\% & 11.7\% & 0.99 & 95.7\% & 12.0\% \\
Soil Temperature& 1.00 & 100.0\%&    0.0\% & 1.00 & 100.0\%&    0.0\% \\
Leaf Area Index & 1.00 & 100.0\%&    0.0\% & 1.00 & 100.0\%&    0.0\% \\
Precipitation   & 1.00 & 87.8\% &  66.9\% & 1.00 & 91.7\% &   54.9\% \\
Solar Radiation & 1.00 & 91.7\% &  111.3\% & 1.00 & 93.9\% &  143.9\% \\
\midrule
Average         & 1.00 & 94.0\% &  34.3\% & 1.00 & 95.7\% &  34.5\% \\
\bottomrule
\end{tabular}}
\end{table*}

\paragraph{Results}
As shown in Table~\ref{tab:joint_intervention},
covariance-consistent joint interventions preserve the dominant spatial
organization of the original single-variable response maps. Across the
seven climate-variable groups, the average Spearman correlations are
approximately $1.00$ for both T2M and VPD, while the average Top-$K$
overlaps reach $94.0\%$ and $95.7\%$, respectively. These results
indicate that the rankings of the most responsive regions remain largely
unchanged when correlated variables are jointly adjusted.

The response magnitudes are moderately more sensitive to the intervention
specification, with average amplitude changes of $34.3\%$ for T2M and
$34.5\%$ for VPD. The largest changes occur for solar-radiation and
precipitation interventions, whereas temperature, VPD, and soil-moisture
interventions exhibit substantially smaller variations. This suggests
that multivariate coupling mainly modulates the strength of the learned
responses without altering their dominant spatial pathways.

Overall, the high rank correlations and Top-$K$ overlaps indicate that
the discovered teleconnection structures are not solely artifacts of
holding physically related variables fixed. Nevertheless, the variation
in response magnitude shows that the estimated teleconnection strength
can depend on the intervention specification. Covariance-consistent
interventions remain local, data-derived approximations rather than fully
realizable physical interventions, and should therefore be interpreted
as robustness tests of model-implied teleconnection hypotheses rather
than formal causal effects.
\section{Independent Validation of Teleconnections}
\label{sec:independent_validation}

To further assess the scientific relevance of the 
model-implied teleconnections beyond qualitative case 
studies and internal robustness analyses, we conduct 
additional quantitative comparisons with two 
observation-based references: lagged cross-correlation \cite{haugh1976checking}
and PCMCI \cite{runge2019detecting} across the 46 IPCC 
AR6 land regions. These comparisons evaluate the 
consistency between model-implied directional responses 
and observational climate dependencies from complementary 
perspectives.

\paragraph{Standardized Teleconnection Response}
To facilitate comparisons across climate variables with 
different physical units and intrinsic variability, we 
normalize the intervention-induced prediction change 
by the training-period standard deviation of the 
corresponding target variable:
\begin{equation}
R_{s\rightarrow r}^{(g,d)}
=
\frac{\delta_{s,g}}
{\sigma_{r,d}^{\mathrm{train}}}
\widehat{\mathcal T}_{s\rightarrow r}^{(g,d)},
\end{equation}
where $\delta_{s,g}$ denotes the intervention magnitude, 
$\widehat{\mathcal T}_{s\rightarrow r}^{(g,d)}$ is the 
estimated directional teleconnection strength, and 
$\sigma_{r,d}^{\mathrm{train}}$ denotes the training-period 
standard deviation of target variable $d$ in region $r$. 
The resulting dimensionless response measures the 
prediction change relative to the natural variability 
of the target variable.

\paragraph{Lagged Cross-Correlation}
Lagged cross-correlation characterizes statistical 
dependencies between climate variables across 
geographically distant regions at different temporal 
lags. To evaluate the agreement between model-implied 
responses and observational dependencies, we compute 
Spearman's rank correlation coefficient:
\begin{equation}
\rho^{(g,d)}
=
\operatorname{Spearman}
\left(
|R^{(g,d)}|,
|C_{\mathrm{lag}}^{(g,d)}|
\right),
\end{equation}
where $R^{(g,d)}$ and $C_{\mathrm{lag}}^{(g,d)}$ denote 
the vectors of standardized model responses and 
corresponding observational lagged cross-correlation 
coefficients, respectively, over the evaluated 
source--target region pairs. Absolute values are used 
to assess the consistency of connection-strength 
rankings rather than response signs.

\paragraph{PCMCI-Based Comparison}
We further evaluate the correspondence between 
model-implied teleconnections and observational 
links identified by PCMCI \cite{runge2019detecting}. 
Unlike pairwise correlation analysis, PCMCI employs 
conditional independence testing to identify 
time-lagged dependencies while accounting for 
autocorrelation and potential common drivers under 
its underlying assumptions.

We use the absolute standardized responses as 
continuous ranking scores and PCMCI-identified 
links as binary reference labels. The retrieval 
performance is evaluated using Average Precision 
(AP), normalized by the prevalence of positive links:
\begin{equation}
\mathrm{AP\ Lift}
=
\frac{\mathrm{AP}}{P_{\mathrm{link}}},
\end{equation}
where
\begin{equation}
P_{\mathrm{link}}
=
\frac{N_{\mathrm{link}}}{N_{\mathrm{candidate}}},
\end{equation}
and $N_{\mathrm{link}}$ and $N_{\mathrm{candidate}}$ 
denote the numbers of PCMCI-identified links and 
candidate links, respectively. An AP lift greater 
than one indicates retrieval performance above 
the link-prevalence baseline.

\begin{table*}[t]
\centering
\caption{Representative quantitative comparisons between 
model-implied teleconnections and observation-based references.}
\label{tab:independent_validation}
\begin{tabular}{llllc}
\toprule
Reference & Source $\rightarrow$ Target & Direction 
& Metric & Result \\
\midrule
Lagged Correlation 
& SWVL1 $\rightarrow$ T2M 
& World $\rightarrow$ Amazon 
& Spearman $\rho$ & 0.637 \\

Lagged Correlation 
& SWVL2 $\rightarrow$ T2M 
& World $\rightarrow$ Amazon 
& Spearman $\rho$ & 0.611 \\

PCMCI 
& T2M $\rightarrow$ T2M 
& Amazon $\rightarrow$ World 
& AP Lift & 3.71$\times$ \\

PCMCI 
& VPD $\rightarrow$ VPD 
& Amazon $\rightarrow$ World 
& AP Lift & 3.00$\times$ \\
\bottomrule
\end{tabular}
\end{table*}

\paragraph{Results and Discussion}
Table~\ref{tab:independent_validation} summarizes 
representative quantitative comparisons with the two 
observational references. For World-to-Amazon 
interactions, the model-implied T2M responses to 
perturbations in the first and second soil moisture 
layers achieve Spearman correlations of 0.637 and 
0.611 with observational lagged cross-correlation, 
respectively. For Amazon-to-World interactions, 
ClimFlow retrieves PCMCI-identified links with AP 
lifts of 3.71$\times$ and 3.00$\times$ for T2M and VPD, 
respectively, indicating an enhanced retrieval of 
observational links relative to the link-prevalence 
baseline.

Overall, the results reveal partial and 
variable-dependent agreement between model-implied 
directional responses and observational climate 
dependencies. Although the overall correspondence 
remains modest, the agreement observed for selected 
variable pairs suggests that the learned forecasting 
dynamics capture aspects of observationally supported 
climate interactions.

Importantly, model-implied directional sensitivities 
and observational statistical dependencies characterize 
related but non-equivalent aspects of climate 
variability. While lagged cross-correlation and PCMCI 
identify statistical dependencies from observations, 
ClimFlow quantifies the predicted responses to 
controlled regional perturbations within a trained 
nonlinear forecasting model. Therefore, these 
comparisons provide complementary evidence supporting 
ClimFlow as a model-based hypothesis-generation 
framework, rather than establishing physical causal 
effects. Further validation using independent physical 
diagnostics and climate model experiments remains an 
important direction for future research.
\section{Cascading Analysis}
Climate teleconnections are often realized through multi-stage
propagation rather than direct point-to-point interactions. For example,
an anomaly originating over the Amazon may first affect atmospheric and
land--surface conditions over Africa before influencing the
South Asia--Tibetan Plateau region. We therefore investigate whether the
trained forecasting model encodes such cascading interaction pathways
through a two-stage counterfactual replay procedure.

Let $s$, $m$, and $r$ denote the source, candidate intermediate, and
target regions, respectively. In our analysis, the Amazon is treated as
the source region, Central Africa (CAF) or Southeast Africa (SEAF) as
candidate intermediate regions, and the Tibetan Plateau as the target
region.

\paragraph{Stage 1: source intervention}
We first perturb climate variable $g$ in source region $s$ while keeping
all other inputs fixed. The response induced at candidate intermediate
region $m$ is

\begin{equation}
\Delta_{s\rightarrow m}^{(g)}
=
\mathbb{E}\!\left[
\hat{Y}_m
\,\middle|\,
do\!\left(
X_s^{(g)}
:=
X_s^{(g)}+\delta_{s,g}
\right)
\right]
-
\mathbb{E}\!\left[\hat{Y}_m\right].
\label{eq:first_stage}
\end{equation}

This quantity describes how the learned state of the candidate
intermediate region changes after the source intervention.

\paragraph{Stage 2: intermediate-region replay}
We then use the source-induced response at region $m$ to construct a
second intervention at the candidate intermediate region. Specifically,
we search over a bounded set of perturbations
$\alpha\sigma_{m,g}$ and select the perturbation whose local response at
$m$ most closely matches the response originally induced by the source:

\begin{equation}
\alpha_{s,m}^{*(g)}
=
\arg\min_{\alpha\in\mathcal A}
\left|
\Delta_{m\rightarrow m}^{(g)}(\alpha)
-
\Delta_{s\rightarrow m}^{(g)}
\right|,
\label{eq:replay_search}
\end{equation}

where

\begin{equation}
\Delta_{m\rightarrow m}^{(g)}(\alpha)
=
\mathbb{E}\!\left[
\hat{Y}_m
\,\middle|\,
do\!\left(
X_m^{(g)}
:=
X_m^{(g)}+\alpha\sigma_{m,g}
\right)
\right]
-
\mathbb{E}\!\left[\hat{Y}_m\right].
\end{equation}

The selected perturbation
$\alpha_{s,m}^{*(g)}\sigma_{m,g}$ can therefore be interpreted as a
bounded input-level replay of the state change that the source
intervention produced at the candidate intermediate region.

We subsequently apply this replayed perturbation at region $m$ and
measure its downstream response at target region $r$:

\begin{equation}
\Delta_{m\rightarrow r,\mathrm{replay}}^{(g)}
=
\mathbb{E}\!\left[
\hat{Y}_r
\,\middle|\,
do\!\left(
X_m^{(g)}
:=
X_m^{(g)}
+
\alpha_{s,m}^{*(g)}\sigma_{m,g}
\right)
\right]
-
\mathbb{E}\!\left[\hat{Y}_r\right].
\label{eq:second_stage}
\end{equation}

This two-stage procedure traces a candidate cascading process:
the first intervention propagates from the source to the intermediate
region, and the second intervention replays the induced intermediate
state to examine whether it produces a consistent downstream response
at the target region.

A candidate pathway $s\rightarrow m\rightarrow r$ is regarded as
pathway-consistent when the bounded replay at $m$ reproduces the
source-induced local response and generates a downstream response
consistent with the original source intervention. This analysis does
not estimate a formal causal mediation effect or decompose the total
response into a mediated proportion. Instead, it provides a model-based
test of whether the candidate intermediate region can serve as a
plausible stage in the cascading interaction dynamics learned by the
forecasting model.
For the LAI replay through Central Africa shown in the main text, the
bounded search selected $\alpha^{*}=0.5$.
\begin{figure}
    \centering
    \includegraphics[width=1\linewidth]{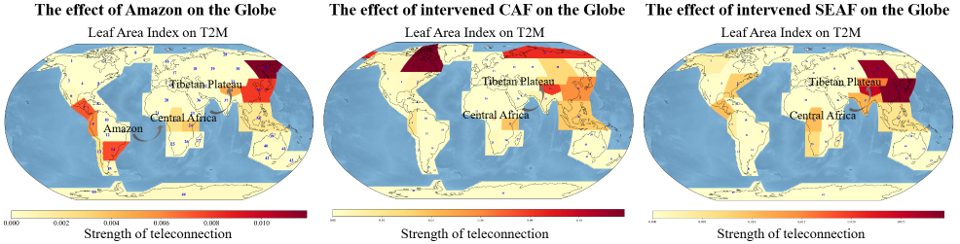}
    \caption{Illustration of the two-stage cascading pathway analysis from the
Amazon to the Tibetan Plateau through a candidate intermediate region.
The source intervention first induces a response at the intermediate
region, which is subsequently replayed as a bounded input perturbation
to examine the resulting downstream response. The analysis evaluates
model-based pathway consistency rather than formal causal mediation.}
    \label{cas2}
\end{figure}

\section{Visualization for the learned teleconnections}
With the trained forecasting model frozen, we conduct a series of counterfactual analyses to investigate the interaction patterns learned by the model from complementary perspectives. The results reveal three key observations.

\begin{enumerate}
    \item \textbf{Different climate variables exhibit distinct teleconnection patterns.}
    Perturbations of different climate variables produce markedly different spatial response maps, suggesting that the model has learned variable-specific interaction mechanisms. In particular, temperature-related variables exhibit relatively smooth and widespread responses, whereas moisture-related variables show stronger nonlinear and spatially heterogeneous propagation, reflecting their different physical coupling processes.

    \item \textbf{Teleconnection pathways vary across physical processes.}
    Rather than following a single fixed route, the learned teleconnection pathways differ across climate variables. Different perturbations activate different intermediate regions, indicating that large-scale climate interactions are governed by multiple propagation mechanisms associated with distinct atmospheric and land--surface processes.

    \item \textbf{The learned teleconnections are directional rather than symmetric.}
    The spatial response obtained by perturbing the Amazon differs substantially from that obtained by perturbing all other regions while observing the Amazon. This asymmetry demonstrates that the learned interactions represent directed teleconnections instead of undirected statistical associations, highlighting the advantage of the proposed counterfactual analysis over conventional correlation-based approaches.
\end{enumerate}
\begin{figure*}[!htp]
    \centering
    \includegraphics[width=0.75\linewidth]{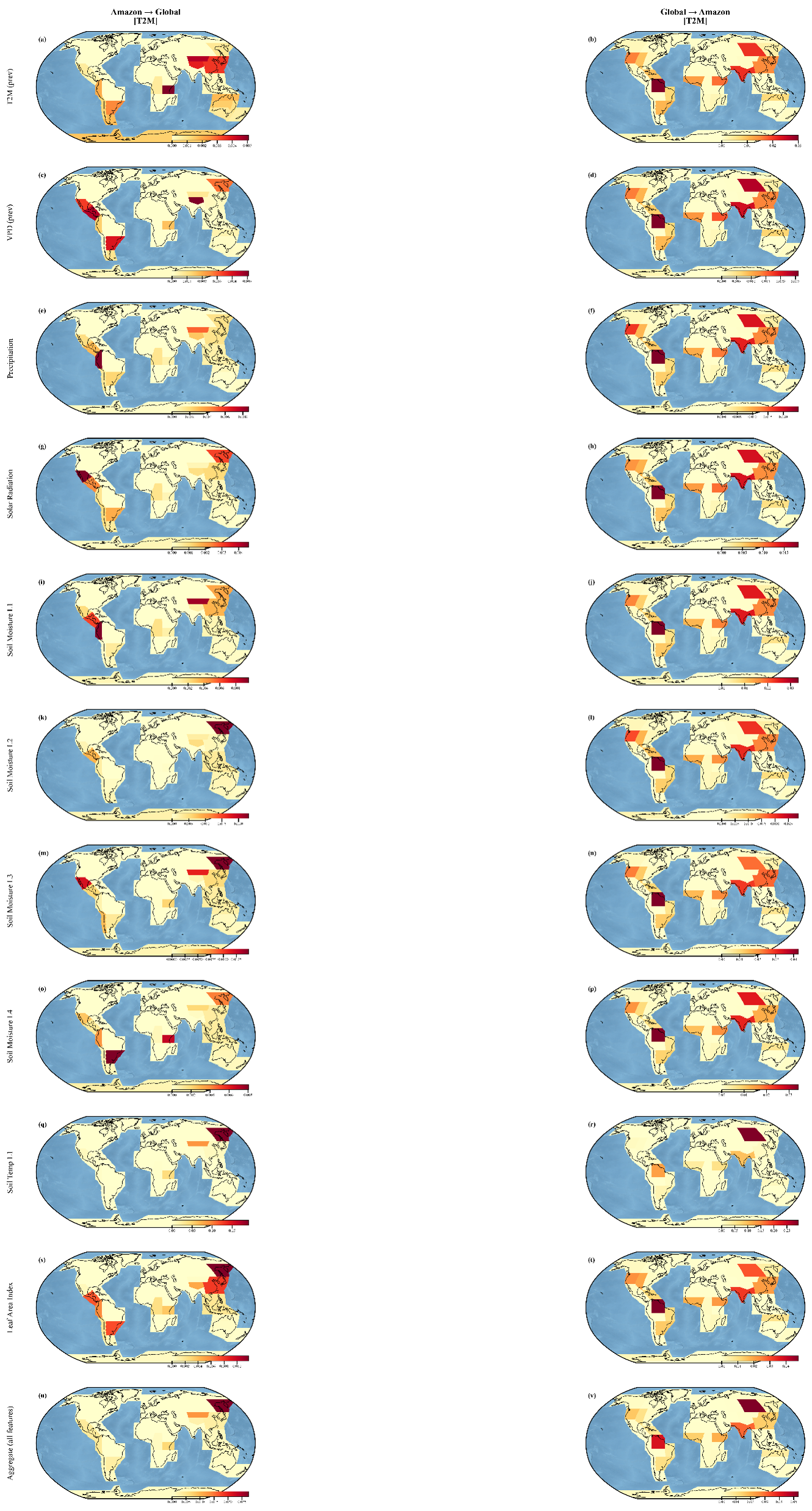}
    \caption{The Teleconnection strength between ARA and TP among different variables on T2M.}
    \label{all_t2m}
\end{figure*}
\begin{figure*}[!htp]
    \centering
    \includegraphics[width=0.7\linewidth]{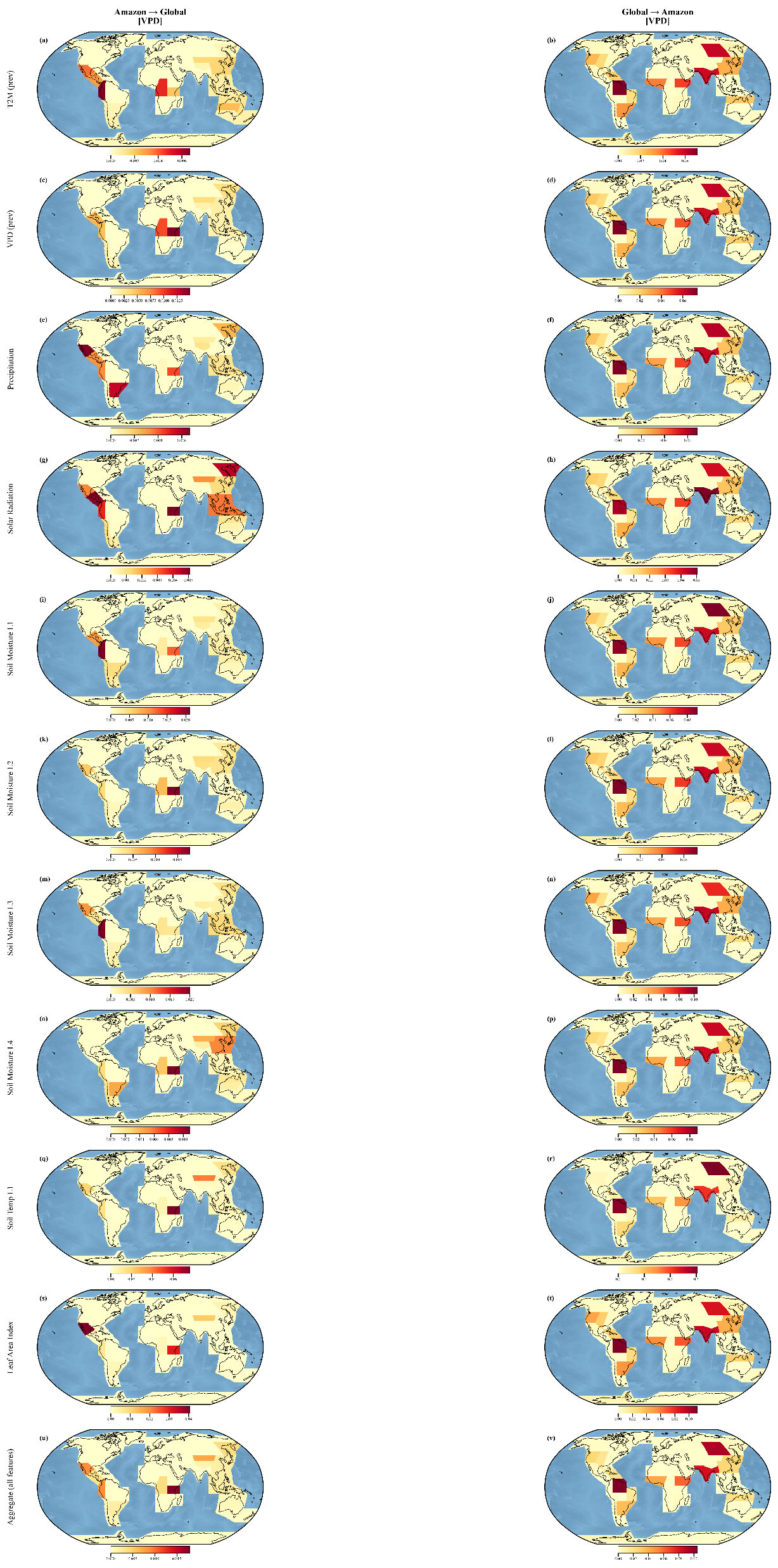}
    \caption{The Teleconnection strength between ARA and TP among different variables on VPD.}
    \label{all_vpd}
\end{figure*}
\begin{figure*}[!htp]
    \centering
    \includegraphics[width=0.7\linewidth]{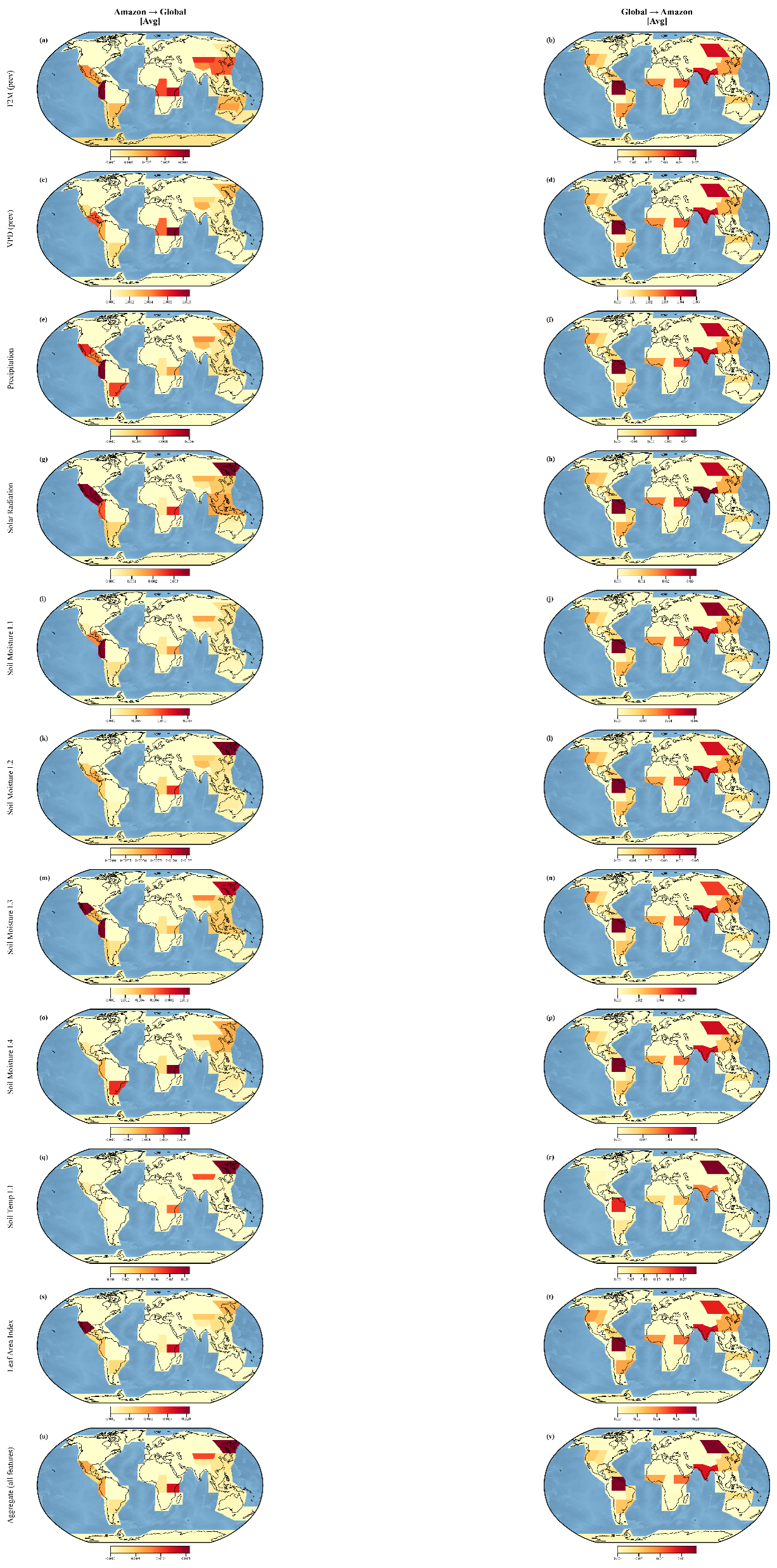}
    \caption{The Teleconnection strength between ARA and TP among different variables on the average performance.}
    \label{all_avg}
\end{figure*}
\section{Limitations and Future Work}

First, the discovered teleconnection strengths reflect the interaction patterns learned by the forecasting model rather than identified physical causal effects. Their reliability therefore depends on the predictive quality of the underlying model. Although the discovered patterns agree with established climate mechanisms, the proposed counterfactual analysis probes learned climate dynamics through controlled input perturbations rather than Pearlian causal identification. Integrating forecasting models with formal causal identification techniques is an important direction for future work.

Second, the current framework perturbs one climate variable at a time while keeping all remaining variables fixed. Although this design enables controlled interpretation, climate variables are strongly coupled through land--atmosphere interactions. Multi-variable or coupled interventions may better capture nonlinear feedbacks and reveal more realistic teleconnection responses.

Third, our experiments are conducted over 46 IPCC AR6 land regions, where climate variables are spatially aggregated for regional teleconnection analysis. Extending the framework to grid-level prediction would substantially increase computational complexity and require scalable graph representations capable of modeling heterogeneous local processes together with large-scale climate propagation.

Finally, the transport graph is a monthly climatology: UTrack provides 12 monthly moisture-transport templates, so the graph carries seasonal but not year-specific circulation information, and we assume that these seasonal patterns are stationary over the study period. Detrending and climatology removal are likewise computed over the full 1981--2021 period. Year-specific transport fields and anomalies defined from the training period alone would give a stricter evaluation and are left for future work.

Despite these limitations, we believe that combining physically informed forecasting models with counterfactual analysis provides a promising step toward interpretable climate prediction and hypothesis generation for climate teleconnections.

\section{Broader Implications}
Beyond climate forecasting, our work suggests a broader paradigm in which predictive models can be leveraged to generate scientific hypotheses through structured interventions. The discovered maps should not be used as direct evidence for climate intervention or policy decisions. They are intended to prioritize hypotheses for subsequent verification using independent reanalysis products, process-based climate simulations, moisture-tracking systems, and formal causal inference tools. The proposed counterfactual framework is model-agnostic and can be readily applied to other spatio-temporal graph prediction problems, such as epidemiology (e.g., quantifying how interventions in one city influence disease spread), economics (e.g., tracing the propagation of supply-chain disruptions through trade networks), and neuroscience (e.g., characterizing how stimulation of one brain region influences activity in others). Across these domains, the workflow remains the same: a predictive model is first trained to capture complex system dynamics, after which counterfactual interventions are performed to quantify directed influences and reveal interpretable interaction patterns.

\end{document}